\documentclass{article} 
\PassOptionsToPackage{table}{xcolor}
\usepackage{iclr2026_conference,times}

\usepackage{amsmath,amsfonts,bm}

\def\eqref#1{equation~\ref{#1}}

\def\1{\bm{1}}

\DeclareMathAlphabet{\mathsfit}{\encodingdefault}{\sfdefault}{m}{sl}
\SetMathAlphabet{\mathsfit}{bold}{\encodingdefault}{\sfdefault}{bx}{n}

\usepackage{hyperref}
\usepackage{url}
\usepackage{booktabs}
\usepackage{graphicx}
\usepackage{multirow}
\usepackage{amsmath,amssymb,amsthm}
\usepackage{xcolor}
\definecolor{rowhl}{RGB}{232,242,255}
\usepackage{tcolorbox}
\tcbuselibrary{listings,skins}
\usepackage{float}
\usepackage{algorithm}
\usepackage{algorithmic}
\makeatletter
\renewcommand\paragraph{\@startsection{paragraph}{4}{\z@}{0.5ex plus 0.2ex minus 0.1ex}{-1em}{\normalfont\normalsize\bfseries}}
\makeatother
\newtcolorbox{promptbox}[1][]{
  enhanced, colback=gray!5, colframe=gray!60,
  fonttitle=\bfseries\small, title=#1,
  boxrule=0.5pt, arc=2pt, left=6pt, right=6pt, top=4pt, bottom=4pt,
  fontupper=\small\ttfamily
}

\newtheorem{definition}{Definition}

\newtheorem{proposition}{Proposition}
\newtheorem{claim}{Claim}
\newtheorem{lemma}{Lemma}
\newtheorem{assumption}{Assumption}

\title{Equilibrium of Thoughts: Reasoning as Iterative Stabilization Under Adversarial Probing}

\author{Ning Liu \\
Independent Researcher \\
\texttt{ningliu@umich.edu}
}

\usepackage{adjustbox}
\iclrpreprintcopy
\begin{document}

\maketitle

\begin{abstract}

Reasoning frameworks from Chain-of-Thought to Tree-of-Thoughts are \emph{constructive}: they build an answer step by step, so a single early error cascades and is rarely caught. We propose \textbf{Equilibrium of Thoughts (EoT)}, which reframes reasoning as \emph{stabilization under adversarial probing}: generate an answer, attack it for the single strongest objection, revise if the attack lands, and repeat until the critic concedes. The accepted answer is the reasoning equilibrium, motivated by fixed-point, argumentation, and game-theoretic perspectives. Our central finding concerns \emph{who should attack}. Self-critique helps, but the bottleneck is the \emph{critic}. Holding the reasoner fixed and varying only the adversary, we show a strong \emph{cross-model} critic gives the largest gains: it rescues a weak reasoner ($+20$ on AIME for a 32B model) and lets critic capability substitute for reasoner capability, while a \emph{same-family} critic helps less, and of two equally accurate critics the one whose errors overlap less with the reasoner's helps more. This prompt-only recipe helps across math, science, code, and multi-hop QA, including benchmarks where multi-agent debate \emph{degrades} accuracy, and with a self-critic it is statistically indistinguishable from debate at about $60\%$ of its tokens. Finally, EoT \emph{wraps} an initializer instead of replacing it: composed on Tree-of-Thoughts with the same critic, it reaches $93.3$ on AIME-2024 ($86.7$ for ToT alone), at the cost of tree search. Adversarial critique thus complements constructive reasoning: the stronger the initializer, the higher EoT reaches.

\end{abstract}

\section{Introduction}
\label{sec:intro}

The dominant paradigm for language model reasoning is \emph{constructive}: generate a chain of intermediate steps whose final step yields the answer~\citep{wei2022chain,nye2021scratchpad}. Subsequent work expands the construction from a chain to a tree~\citep{yao2023tree}, a graph~\citep{besta2024got}, or a guided search~\citep{sel2024aot}, spending test-time compute to explore more paths. But constructive methods share a structural weakness: \emph{errors cascade}. Because each step rests on the ones before it, a single mistake at step~3 silently corrupts steps~4 through~10, and searching over a flawed prefix rarely recovers. Exploring more paths raises the odds of finding a good one, but does little to certify that the path returned is sound. Construction can find the answer, yet on its own it cannot verify one.

How do humans guard against this? Not by deriving more carefully, but by \emph{trying to break} what they have derived. A scientific claim earns confidence not because its derivation looked clean but because it has withstood concerted attempts at refutation~\citep{popper1963conjectures}, and a mathematical proof is hardened precisely by the counterexamples it survives~\citep{lakatos1976proofs}. Correctness, on this view, is not a property of how an answer was \emph{built}. It is a property of whether the answer can be \emph{broken}.

We bring this principle to language-model reasoning. Instead of asking ``how do I construct the right answer?'', we ask ``\emph{what answer survives every attack?}'' This reframes reasoning from construction to \textbf{stabilization}: an answer is a candidate to be stress-tested instead of a chain to be extended, and the output is whatever remains standing once no further objection lands. We call the surviving answer a \emph{reasoning equilibrium} and the method that finds it \textbf{Equilibrium of Thoughts (EoT)}, a simple loop: generate an initial answer; \emph{attack} it for the single strongest objection; if no valid objection exists the answer is at equilibrium and is returned; otherwise \emph{revise} to address the objection and repeat. The method needs only two prompt templates (attack and revise) and no training, search tree, or problem-specific design, yet it induces reasoning dynamics fundamentally unlike construction: compute is spent on \emph{stress-testing} an answer, where prior methods \emph{extend} or \emph{resample} it.

\begin{figure}[t]
\centering
\includegraphics[width=\linewidth]{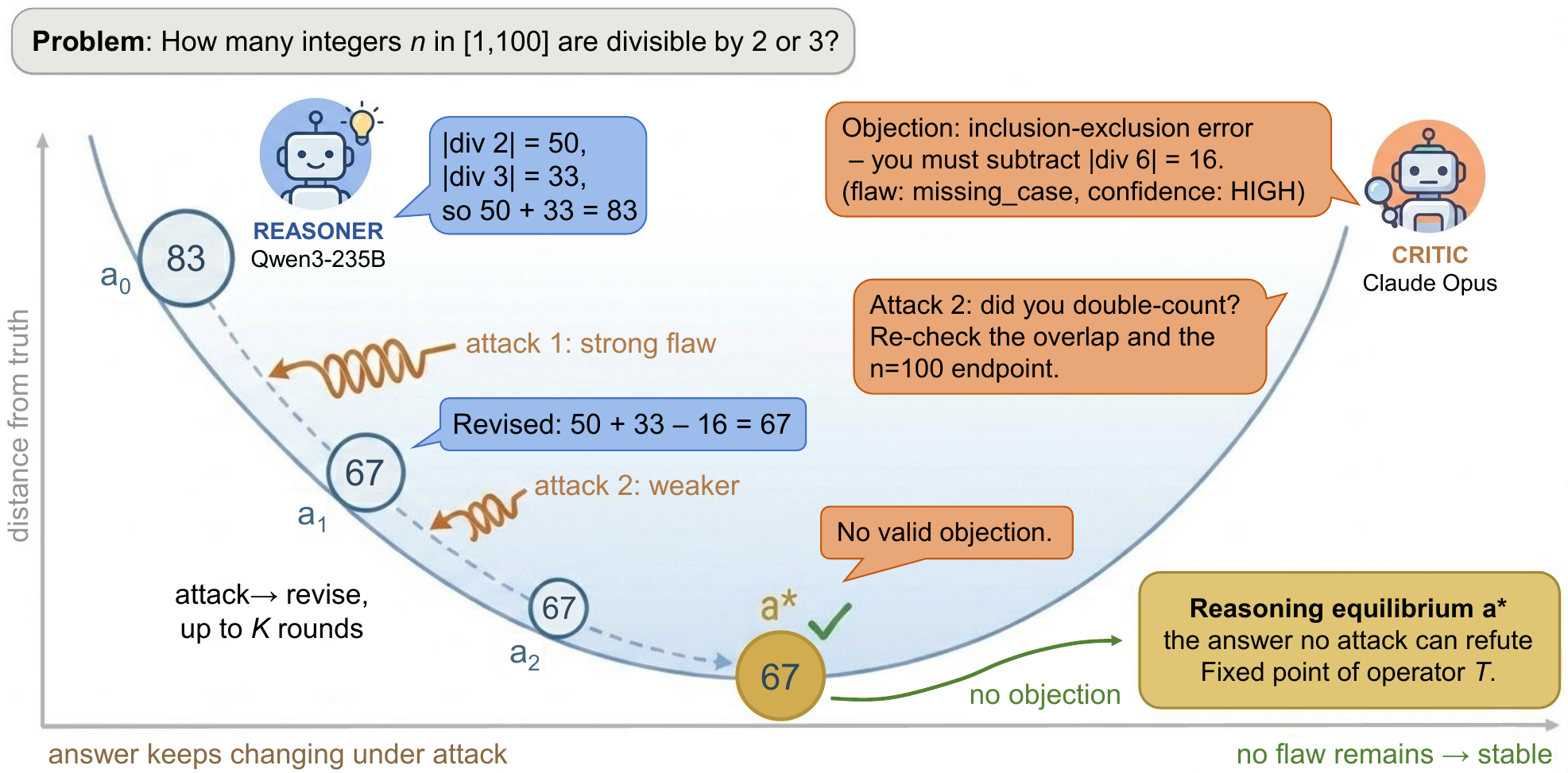}
\caption{\textbf{Equilibrium of Thoughts (EoT)} reframes reasoning as stabilization under cross-model adversarial attack. A \emph{reasoner} produces an initial answer, a \emph{critic from a different model family} attacks it for the single strongest objection, the reasoner revises, and the loop repeats until the answer reaches the \emph{reasoning equilibrium}, a fixed point of the attack--revise operator at which the critic concedes (on math, the critic prompt asks only for a specific flaw, not for an answer). On the worked example, the reasoner's $50{+}33{=}83$ omits the inclusion--exclusion overlap, the critic flags it, and the revised $50{+}33{-}16{=}67$ survives further attack. Our central finding: a critic with complementary errors can identify flaws that the reasoner misses. Critic reliability also matters: a critic that is too weak can introduce more errors than it corrects.}
\label{fig:method}
\end{figure}

\paragraph{Why attack instead of self-check?} A natural objection is that this is just self-correction by another name: ``why not ask the model to check its own work?'' The distinction is the crux of the method. Self-correction asks a \emph{metacognitive} question (``is my answer good?''), and a growing body of evidence shows language models answer it unreliably: they cannot self-correct reasoning without external signals~\citep{huang2023selfcorrection}, their introspective reports are largely unfaithful~\citep{singh2026introspect,wang2026mirror}, and they show no individuated metacognition~\citep{moran2026metacognition}. EoT never poses that question. It asks an \emph{adversarial} one (``find a specific flaw''), which exploits a basic asymmetry: \emph{exhibiting one concrete counterexample is easier and more reliable than holistically judging quality}, just as verifying a proof is easier than producing it~\citep{lightman2023verify}.

\paragraph{Self-critique has limits.} The asymmetry buys reliability only if the critic can actually find the flaw. Our experiments show that self-attack can help, but its gains are limited when the reasoner and critic share systematic errors, because the same blind spots that produce the error also hide it from the critic. A critic with more complementary errors can identify flaws that self-critique misses. Holding the reasoner fixed and swapping in a strong critic from a \emph{different model family} rescues a weak reasoner by up to $+20$ points, whereas a same-family critic helps less. Both critic strength and error complementarity matter: of two critics with equal standalone accuracy, the one whose errors overlap less with the reasoner's yields the larger gain. Debate obtains a weak form of such complementarity from temperature-sampled copies of one model; with a single complementary critic, EoT comes close to debate at lower cost, and because it only \emph{stress-tests} an answer, it composes with a stronger initializer.

\paragraph{Motivation for the stopping rule.} Stopping when ``no objection lands'' is not an arbitrary cutoff: when the critic concedes, the answer is a fixed point of the attack--revise operator relative to that critic. Game-theoretic~\citep{osborne1994gametheory}, argumentation-theoretic~\citep{dung1995acceptability}, and order-theoretic~\citep{tarski1955fixedpoint} views motivate this rule; the interpretation is specific to the critic and does not certify correctness. Under explicit conditions on the critic and the revision process, we derive sufficient conditions for non-negative expected accuracy drift and for geometric decay of an error potential. The same framing subsumes prior methods as special cases: Chain-of-Thought (CoT) is EoT with zero attack rounds, self-correction is EoT with one \emph{metacognitive} round, and debate is EoT whose adversary must mount a full counter-position in place of a single objection. Our core contributions are:
\begin{itemize}
    \itemsep0.15em
    \item We introduce EoT, a structured refinement protocol that reframes reasoning from construction to adversarial stabilization, with conditional results on accuracy drift and convergence that predict its failure modes and subsume CoT, self-correction, and debate as special cases.
    \item We identify the critic as the bottleneck: fixing the reasoner and varying only the adversary, a strong cross-model critic gives the largest gains, a same-family critic helps less, and of two equally accurate critics the one whose errors overlap less with the reasoner's helps more.
    \item We demonstrate one recipe across four domains, and show that it composes: with a cross-model critic, a prompt-only EoT helps on math, science, code, and multi-hop QA with no per-benchmark tuning, and because it \emph{wraps any initializer}, it composes unchanged with Tree-of-Thoughts (ToT), with the initializer setting both the ceiling and the cost. With measured compute, a self-critic EoT is statistically indistinguishable from multi-agent debate in accuracy at about $60\%$ of its tokens.
    \item We show that convergence speed is a free difficulty signal: because easy problems concede on the first attack and hard ones iterate, rounds-to-equilibrium predicts correctness \emph{before} the gold answer is known, an unsupervised triage signal EoT yields at no extra cost.
\end{itemize}

\section{Related Work}
\label{sec:related}

\paragraph{Constructive reasoning paradigms.}
CoT~\citep{wei2022chain} and scratchpads~\citep{nye2021scratchpad} show that emitting intermediate steps improves reasoning. Self-Consistency~\citep{wang2023selfconsistency} samples many chains and majority-votes, buying \emph{coverage} through parallel diversity, and strategy-diversified reasoning within one model behaves as a cross-model ensemble in disguise~\citep{liu2026onemodel}. ToT~\citep{yao2023tree}, Graph-of-Thoughts (GoT)~\citep{besta2024got}, Algorithm of Thoughts~\citep{sel2024aot}, and Buffer of Thoughts~\citep{yang2024bot} enrich the \emph{topology} of construction with search, backtracking, and reusable templates, and later work selects this topology adaptively~\citep{besta2025demystifying,pandey2025agot,fricke2026fot,hao2026rlot}. All of these are \emph{constructive}: they expand or reorganize the space of paths along which an answer is \emph{built}, so all remain vulnerable to a sound-looking but wrong path. EoT is orthogonal and composable: it \emph{stress-tests} a finished answer without building one, and wraps the output of any such method.

\paragraph{Iterating on an answer: self-correction and debate.}
A second family revisits an answer after producing it. Self-correction iterates ``critique-then-improve''~\citep{shinn2023reflexion,madaan2023selfrefine}, critique models can be trained to supervise reasoning at test time~\citep{xi2024critique}, and model-generated critiques and revisions can construct training data~\citep{bai2022constitutional}. EoT is training-free and differs in requiring the critic to produce a single specific objection or concede, which also serves as the stopping rule. Self-correction's reliability is fragile: it \emph{degrades} reasoning without external feedback~\citep{huang2023selfcorrection} and helps mainly when an external signal is present~\citep{kamoi2024selfcorrection}. Multi-agent debate instead has agents argue toward consensus~\citep{du2024debate,liang2023encouraging}. EoT differs from both in \emph{what the critic does} and \emph{who it is}. It replaces self-correction's metacognitive ``did I err?'' with the adversarial ``produce a specific counterexample,'' isolated by our compute-matched self-correction baseline. Debate is \emph{position-vs-position}, where each agent authors a full rival solution. EoT is \emph{position-vs-objection}: it needs only one flaw and so yields a clean binary convergence signal debate lacks. We further argue debate's effectiveness owes less to argumentation than to the \emph{decorrelation} between its temperature-sampled agents, a stronger form of which EoT obtains directly from a single different-family critic. Both are recoverable as constrained instances of EoT.

\paragraph{Allocating test-time compute.}
A third family asks how to \emph{spend} inference compute, which can rival scaling parameters~\citep{snell2025scaling,muennighoff2025s1}: by sampling more chains, training models to deliberate at length~\citep{deepseek2025r1}, or matching effort to difficulty via strategy selection~\citep{sui2025metareasoner}, meta-CoT~\citep{xiang2025metacot,gao2024metareasoning}, and adaptive depth~\citep{shen2025dast}. Compute can also be spent on latent reasoning depth, where test-time compute tracks circuit depth~\citep{liu2027scalinglaws}, or on an agent's epistemic working memory for multi-hop reasoning~\citep{liu2026track}. The payoff is uneven, concentrating on math and symbolic tasks~\citep{sprague2024cot} and sometimes \emph{hurting}~\citep{zhou2026overthinking}. EoT introduces a distinct axis, \emph{adversarial critique of a single answer}, that is orthogonal to how the answer was produced, and so \emph{composes} with the sampling and search methods above without replacing them, at lower cost than sampling many chains. It is also adaptive without a difficulty estimator, and the overthinking risk reappears concretely as an over-eager adversary inducing divergence. Both are measured directly.

\paragraph{Verification and argumentation.}
Verifiers and process-reward models score steps or solutions to guide selection~\citep{lightman2023verify}, a verifier's signal can also supervise recurrent draft depth in speculative decoding~\citep{liu2027redraft}, cross-model consensus can outperform process reward models without any trained verifier~\citep{liu2026llms}, and Nash-style aggregation has been used for training-free step verification~\citep{sinha2026nash}. EoT performs \emph{implicit, training-free} verification: the adversary's failure to find a flaw is the acceptance signal, with no separately trained reward model. Dung's abstract argumentation~\citep{dung1995acceptability} motivates this view: an accepted answer is one that withstands the attacks raised against it. We operationalize this argumentation--reasoning correspondence for LLMs, grounded in the epistemology of knowledge-by-refutation~\citep{popper1963conjectures,lakatos1976proofs}.

\section{Equilibrium of Thoughts}
\label{sec:method}

EoT is a short loop, but its stopping rule carries real content: terminating when ``no attack lands'' is well-defined only if we say what an attack, a revision, and surviving them are. We formalize the loop as iterating an \emph{attack--revise operator} toward a fixed point and state when it converges and improves accuracy. The payoff is concrete: the formalism predicts the three failure modes we later observe empirically.

\subsection{Formalization}
\label{sec:formalization}

Let $\mathcal{P}$ be the space of problems and $\mathcal{A}$ the space of (answer, reasoning) pairs. EoT is built from two operators: one that looks for a flaw, and one that repairs it.

\begin{definition}[Attack operator]
$\text{Atk}: \mathcal{P} \times \mathcal{A} \to \mathcal{O} \cup \{\bot\}$ takes a problem and a candidate answer and produces either a specific objection $o \in \mathcal{O}$ or the null objection $\bot$ (indicating no valid flaw was found).
\end{definition}

\begin{definition}[Revise operator]
$\text{Rev}: \mathcal{A} \times \mathcal{O} \times \mathcal{O}^* \to \mathcal{A}$ takes the current answer, the objection, and the history of prior objections, and produces a revised answer that addresses the objection without reintroducing previously fixed flaws.
\end{definition}

\begin{definition}[Attack-Revise operator]
The composite operator $T: \mathcal{A} \to \mathcal{A}$ is defined as:
\[
T(a) = \begin{cases}
a & \text{if } \text{Atk}(P, a) = \bot \\
\text{Rev}(a, \text{Atk}(P, a), H) & \text{otherwise}
\end{cases}
\]
where $H$ is the accumulated history of prior objections.
\end{definition}

\begin{definition}[Reasoning Equilibrium]
\label{def:equilibrium}
An answer $a^* \in \mathcal{A}$ is at \emph{equilibrium} for problem $P$ if $T(a^*) = a^*$, i.e., the attack operator produces no valid objection: $\text{Atk}(P, a^*) = \bot$.
\end{definition}

\paragraph{Three views of the same equilibrium.} Definition~\ref{def:equilibrium} admits three readings, which motivate the stopping rule without establishing formal equivalences. \emph{(i) Game theory.} The interaction is a game-theoretic analogy~\citep{osborne1994gametheory}, not a formal solution: a concession means only that this critic, under this prompt, finds no further valid objection, and says nothing about other critics or correctness. \emph{(ii) Argumentation.} An accepted answer withstands the attacks raised against it~\citep{dung1995acceptability}; we do not construct the argumentation framework needed for a formal preferred-extension statement. \emph{(iii) Fixed points.} When the critic concedes, $T(a^*)=a^*$: an operational fixed point relative to that critic and prompt. We do not establish the lattice and monotonicity conditions of Tarski's theorem~\citep{tarski1955fixedpoint}. Answers returned by cycle resolution, an unchanged revision, or the round cap are not necessarily fixed points, and we report the four termination types separately. Convergence is a separate question: a uniform contraction of an error potential gives geometric decay (a Banach-type argument~\citep{banach1922operations}), a sufficient condition that EoT is not guaranteed to satisfy; the loop terminates regardless.

\paragraph{Algorithm.}
\label{sec:algorithm}
The loop is implemented entirely through prompting, with \emph{generate}, \emph{attack}, and \emph{revise} each a single model call. The attack prompt elicits the \emph{single strongest} objection or an explicit ``NO VALID OBJECTION'' (vague doubts are disallowed, giving a clean binary convergence signal), and the revision prompt is shown the objection plus the history of prior objections, which prevents \emph{regression} (re-introducing a previously-fixed flaw, the cause of oscillation). We also detect oscillation directly: if an extracted answer returns to an earlier value after changing, the loop has cycled, and we resolve the cycle by majority vote over the trajectory. Pseudocode (Algorithm~\ref{alg:eot}) and full prompt templates are in Appendix~\ref{app:prompts}.

\subsection{Theoretical Properties}
\label{sec:theory}

\begin{claim}[Subsumption]
\label{claim:subsumption}
Several established reasoning methods are recovered as special cases of EoT by restricting the iteration budget $K$ and the form of the adversary, as summarized in Table~\ref{tab:subsumption}. EoT generalizes them along two axes: it permits arbitrary iteration ($K \geq 1$) and it tasks the adversary with \emph{finding a flaw}, as opposed to judging quality or authoring an alternative.
\end{claim}

\begin{table}[ht]
\caption{Prior methods as constrained instances of EoT. Each is obtained by limiting the iteration budget, the adversary's task, or both. EoT lifts these restrictions.}
\centering
\small
\begin{tabular}{@{}lll@{}}
\toprule
\textbf{Method} & \textbf{Iteration budget} & \textbf{Adversary} \\
\midrule
CoT & $K = 0$ & none (no probing) \\
Self-correction & $K = 1$ & metacognitive (``did I err?'') \\
Multi-agent debate & $K \geq 1$, distinct model & counter-position (a full rival solution) \\
Self-consistency & parallel (not iterative) & implicit (disagreement across samples) \\
\midrule
\rowcolor{rowhl}
\textbf{Equilibrium of Thoughts} & $K \geq 1$ & explicit objection (``find the flaw'') \\
\bottomrule
\end{tabular}
\label{tab:subsumption}
\end{table}

\begin{proposition}[Monotonicity under competent attack]
\label{prop:monotonicity}
Let accuracy be $\text{Acc}(a_i) = \mathbb{E}[\mathbf{1}[\text{answer}(a_i) = y^*]]$ over a problem distribution, $p_i=\text{Acc}(a_i)$, and, in a simplified two-state model, suppose the transition depends on the current answer only through its correctness. Conditional on a wrong answer, let $1-c$ be the probability that the critic objects, $s$ the probability that a raised objection identifies a genuine error, and $r$ the probability that the revision then repairs the answer; conditional on a correct answer, let $\epsilon$ be the probability of an objection and $\rho$ the probability that the revision then corrupts it. The one-step change in expected accuracy is $\Delta_i=(1-p_i)(1-c)\,s\,r-p_i\,\epsilon\,\rho$, so expected accuracy is non-decreasing, $\text{Acc}(a_{i+1}) \geq \text{Acc}(a_i)$, if and only if $(1-p_i)(1-c)\,s\,r \ge p_i\,\epsilon\,\rho$. Positive $s$, $r$ and $c<1$ guarantee a positive repair term, but not non-negative drift: the corruption term must also be controlled.
\end{proposition}

\begin{proposition}[Convergence]
\label{prop:convergence}
Suppose the attack--revise step satisfies a uniform expected contraction condition, $\mathbb{E}[V(a_{i+1}) \mid \mathcal{F}_i] \le \kappa\, V(a_i)$ for some $0<\kappa<1$ and a non-negative potential $V$ that vanishes exactly at correct answers. Then $\mathbb{E}[V(a_i)] \le \kappa^i\, \mathbb{E}[V(a_0)]$, so $O(\log(1/\epsilon))$ iterations suffice to make the expected potential smaller than $\epsilon$. This is a sufficient condition for geometric decay of the potential, not a property we establish for EoT; it does not by itself imply that EoT reaches a correct answer or a critic concession within the round cap (Appendix~\ref{app:proofs} gives the stronger statements that hold under additional assumptions).
\end{proposition}

\paragraph{The assumptions name the failure modes.} The value of Propositions~\ref{prop:monotonicity}--\ref{prop:convergence} is that violating each assumption predicts a \emph{distinct, observable} pathology, and these are exactly the behaviors we find in our experiments: (i) violating \emph{soundness} (a spurious objection) drives a revision away from a correct answer (\emph{divergence}, the ``overthinking'' of \citealp{zhou2026overthinking}); (ii) violating \emph{completeness} (the adversary misses a real flaw) halts at a wrong answer (\emph{premature convergence}); and (iii) violating \emph{contractivity} (a revision that trades one flaw for another of equal weight) cycles between answers (\emph{oscillation}), which is why we track objection history and detect cycles explicitly. Thus the theory is not decorative: each condition is a lever we can probe (attacker strength, cross-model adversaries, history ablation) and each failure is one we can measure. Appendix~\ref{app:proofs} proves both propositions under an explicit probabilistic model, expressing each assumption as a measurable critic parameter (false-objection rate $\epsilon$, completeness defect $c$, contraction factor $\kappa$), so the conditions are checkable.

\paragraph{The critic's identity is the primary design lever.}
\label{sec:variants}
This theory has an immediate design consequence: since the conditions of both propositions are \emph{critic} properties ($\epsilon$, $c$, $\kappa$), the binding design choice is \emph{who attacks} more than how. The attacker and reviser need not be the same model, and this is the central axis of the paper: our experiments show that EoT's gains depend on a critic that is reliable relative to the reasoner and whose errors differ from the reasoner's. We therefore treat the \emph{critic's identity} as the primary knob: the secondary axes we ablate (Appendix~\ref{app:ablations}), attack \emph{granularity} (full chain vs.\ per-step) and \emph{strength} (lenient vs.\ strict), do not rival it.

\section{Experimental Setup}
\label{sec:experiments}

\paragraph{Benchmarks.}
We evaluate on eight benchmarks spanning four reasoning types, chosen to test both the difficulty axis our thesis predicts and whether the method generalizes beyond math. \emph{Competition math}: grade-school arithmetic (\textbf{GSM8K}; \citealp{cobbe2021gsm8k}, near-saturated, limited headroom), competition mathematics (\textbf{MATH-500}; \citealp{hendrycks2021math}), and olympiad math (\textbf{AIME 2024} and \textbf{2025}; \citealp{aime2024}), the close-but-flawed regime where long derivations make cascading errors dominant. \emph{Graduate science}: \textbf{GPQA}~\citep{rein2024gpqa}, multi-hop reasoning under uncertainty. \emph{Code}: \textbf{HumanEval}~\citep{chen2021humaneval}, graded by executing held-out unit tests, where verification is the canonical task and correctness is objective instead of string-matched. \emph{Multi-hop factual QA}: \textbf{MuSiQue}~\citep{trivedi2022musique} and the commonsense MCQ \emph{control} \textbf{ARC-Challenge}~\citep{clark2018arc}, which stress \emph{inductive} reasoning (inference over retrieved facts, as opposed to deductive derivation), where self-critique most catastrophically fails.

\paragraph{Models.}
We choose models so that each cuts a specific question beyond merely adding scale. As \emph{reasoners}: open workhorses (Qwen3-235B, DeepSeek V3.2) and a \emph{size ladder} (Qwen3-32B $\to$ Qwen3-Next-80B $\to$ Qwen3-235B) that traces the capability threshold, plus a reasoning model that already deliberates internally (Kimi K2 Thinking) to test whether external critique is redundant. As \emph{critics}: same-model (self-play), a same-family stronger model (Qwen3-235B), and cross-family models of increasing strength (DeepSeek V3.2, Claude Sonnet 4.6, Claude Opus 4.8). A configured EoT run is specified by its \emph{initializer} and \emph{critic}, written \textbf{EoT (\emph{initializer}, \emph{critic})}, e.g.\ EoT (CoT init., Opus critic), abbreviated EoT (CoT, Opus) in figures. This design makes three questions falsifiable:
\begin{enumerate}
    \itemsep0.1em
    \item Is the binding constraint the reasoner or the critic? (Fix the reasoner and vary only the critic.)
    \item Is the gain driven by critic \emph{strength} or by error \emph{decorrelation}? (Compare a same-family strong critic against a different-family critic of equal strength.)
    \item Does a cross-model critic help models that already reason at length (Kimi), or is its benefit redundant with internal deliberation?
\end{enumerate}

\paragraph{Baselines and protocol.}
We compare against CoT, self-consistency, multi-round self-correction, multi-agent debate, best-of-$N$ with a self-scoring verifier, and, as a strong constructive-search reference, ToT~\citep{yao2023tree}. We report \emph{measured} tokens for every method (Appendix~\ref{app:compute}), and provide an expanded-cap comparison using measured tokens, estimated monetary cost, and mean sequential depth. EoT caps iterations at $K{=}7$ with the strict attacker and revision history enabled, switching to the verification-style attacker (the critic re-solves and objects only on disagreement) on the \emph{inductive} benchmarks (MuSiQue, ARC-Challenge) for optimal performance (Appendix~\ref{app:notricks}). Accuracy is graded by \texttt{math\_verify}~\citep{mathverify} for math, unit-test execution for code, and exact match for MCQ. Decoding settings, the full ablation menu, and per-experiment configurations are in Appendix~\ref{app:setup}.

\section{Results}
\label{sec:results}

\paragraph{Main results.}
Table~\ref{tab:bestconfig} reports the full method suite across all eight benchmarks, holding the reasoner fixed at Qwen3-235B. Our best configuration, EoT with a ToT initializer and a cross-model Opus critic, has the highest accuracy on every \emph{unsaturated} benchmark: $39.4$ on GPQA, $93.3$ on AIME-2024, and tied-best on AIME-2025 ($80.0$), at about four times debate's tokens on AIME-2024 ($251$K vs.\ $60$K) because tree search dominates its cost (Appendix~\ref{app:compute}). Its margin over Qwen-only multi-agent debate is statistically significant where we have the power to test it: on GPQA ($+6.1$, $p{=}0.015$) and on the pooled two-year AIME set ($+11.7$, $p{=}0.007$). The single-year AIME-2024 gap ($+10$) is directionally identical but underpowered at $n{=}30$, so we read AIME pooled (Appendix~\ref{app:significance}). On the near-saturated benchmarks (GSM8K, MATH-500, ARC) all strong methods cluster within noise, as expected where there is no headroom. Two comparisons inside the table preview the mechanism: EoT matches or improves over its \emph{own} initializer on the hard benchmarks (GPQA $39.4$ vs.\ $35.4$, AIME-2024 $93.3$ vs.\ $86.7$), and the same EoT on a weaker CoT initializer trails debate on AIME, so the initializer set that ceiling. The result holds on a second reasoner (DeepSeek V3.2; Appendix~\ref{app:composition}).

\begin{table}[t]
\caption{\textbf{Main results} across all four domains (reasoner fixed at Qwen3-235B; per-cell accuracy, column-best in \textbf{bold}; HEval${=}$HumanEval, ARC-C${=}$ARC-Challenge). EoT (ToT init., Opus critic) has the highest accuracy on every unsaturated deductive benchmark in this table, at the cost of tree search, and ties the field on saturated GSM8K and MATH. The cross-model critic is essential, as the same loop with self-critique trails debate on AIME. $^\dagger$On the \emph{inductive} benchmarks (MuSiQue, ARC-Challenge), the strict attacker already clears CoT (MuSiQue $72.7$/$71.3$, ARC $96.7$/$95.7$ for the CoT/ToT rows), and the verification-style attacker (the critic re-solves and objects only on disagreement) further \emph{optimizes} these, suppressing spurious provenance objections to reach the values shown ($74.7$/$72.7$, $98.0$/$98.3$).}
\label{tab:bestconfig}
\centering\small
\setlength{\tabcolsep}{5pt}
\begin{adjustbox}{max width=\linewidth}
\begin{tabular}{@{}lcccccccc@{}}
\toprule
\textbf{Method} & \textbf{GSM8K} & \textbf{MATH} & \textbf{GPQA} & \textbf{AIME-24} & \textbf{AIME-25} & \textbf{HEval} & \textbf{MuSiQue} & \textbf{ARC-C} \\
\midrule
CoT                   & $95.7$ & $91.8$ & $28.8$ & $33.3$ & $30.0$ & $93.9$ & $70.7$ & $97.0$ \\
Self-Cons.\ (8)       & $97.3$ & $91.6$ & $30.3$ & $30.0$ & $33.3$ & $94.5$ & $70.7$ & $97.3$ \\
Self-Cons.\ (16)      & $97.3$ & $92.6$ & $28.8$ & $33.3$ & $33.3$ & $94.5$ & $72.3$ & $97.3$ \\
Self-Corr.\           & $96.0$ & $95.2$ & $31.3$ & $46.7$ & $53.3$ & $95.7$ & $70.7$ & $97.0$ \\
Self-Corr.\ (multi)   & $94.0$ & $97.0$ & $33.3$ & $73.3$ & $60.0$ & $95.1$ & $67.7$ & $97.0$ \\
Best-of-$N$ ($N{=}8$) & $97.0$ & $91.4$ & $28.3$ & $33.3$ & $26.7$ & $93.9$ & $66.0$ & $97.3$ \\
Debate                & $95.3$ & $\mathbf{97.6}$ & $33.3$ & $83.3$ & $66.7$ & $95.1$ & $68.0$ & $96.3$ \\
ToT                   & $\mathbf{98.0}$ & $97.0$ & $35.4$ & $86.7$ & $\mathbf{80.0}$ & $93.9$ & $66.7$ & $97.3$ \\
\midrule
EoT (CoT, self)      & $94.0$ & $94.8$ & $25.8$ & $56.7$ & $63.3$ & $93.9$ & $60.0$ & $95.3$ \\
EoT (CoT, Opus)      & $97.0$ & $94.0$ & $37.9$ & $73.3$ & $63.3$ & $\mathbf{97.6}$ & $\mathbf{74.7}^\dagger$ & $98.0^\dagger$ \\
\rowcolor{rowhl}
\textbf{EoT (ToT, Opus)} & $97.5$ & $96.5$ & $\mathbf{39.4}$ & $\mathbf{93.3}$ & $\mathbf{80.0}$ & $94.5$ & $72.7^\dagger$ & $\mathbf{98.3}^\dagger$ \\
\bottomrule
\end{tabular}
\end{adjustbox}
\end{table}

\paragraph{The bottleneck is the critic.}
Fixing the reasoner at the weak Qwen3-32B and varying only the adversary (Figure~\ref{fig:slope}, Appendix~\ref{app:isolation}), self-attack does not improve this reasoner's accuracy (AIME $30.0{\to}30.0$): it cannot find the flaws it just made. A stronger \emph{same-family} attacker (Qwen3-235B) helps only marginally ($+0$ on AIME, $+3.1$ on GPQA), consistent with \emph{correlated} blind spots, whereas a strong \emph{cross-family} attacker (Sonnet 4.6) rescues the same weak reasoner by $+20$ on AIME and $+8.6$ on GPQA. The reasoner can execute correct revisions once handed good objections, so generating them is the binding constraint: the generation--verification asymmetry made operational.

\begin{figure}[t]
\centering
\includegraphics[width=0.99\linewidth]{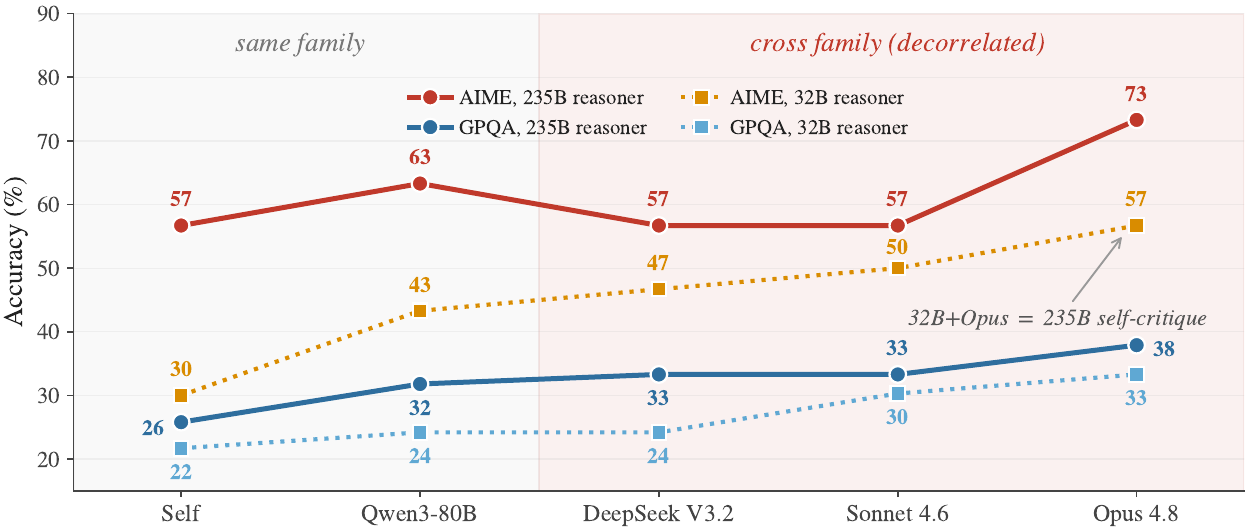}
\caption{Holding the reasoner fixed (Qwen3-235B) and varying only the critic. Within-family critics (grey region) barely move accuracy, whereas cross-family critics (red region) lift it, with the strongest decorrelated critic (Opus) best on both benchmarks. The lift is not monotonic in raw critic strength (a critic must expose \emph{this} reasoner's errors, beyond merely being strong), which is why decorrelation, in addition to strength, matters; the expanded-cap comparison separates the two with critics of matched standalone accuracy.}
\label{fig:ladder}
\end{figure}

\paragraph{Decorrelation is a lever alongside critic strength.}
The critic effect is consistent across the reasoners we test and extends well beyond a weak-model crutch (Figure~\ref{fig:ladder}): even the capable Qwen3-235B reasoner improves by $+16.7$ on AIME and $+12.1$ on GPQA with an Opus critic, and stronger cross-family critics order the gains. Two consequences stand out. \emph{(i) Substitution.} A weak reasoner with a strong critic matches a strong reasoner critiquing itself (AIME $56.7$ either way), so critic capability trades against reasoner capability, and scaling either is a substitutable route past the threshold. \emph{(ii) Strength is not the whole story.} Pairing Qwen3-235B with DeepSeek V3.2, a different family of merely comparable strength (GPQA $30.3$ vs.\ $28.8$), lifts GPQA to $33.3$ ($+7.5$ over self-attack), much of the way to the far stronger Opus critic ($+12.1$). Decorrelated errors appear to contribute beyond raw strength, consistent with the capability-matched comparison in the expanded-cap evaluation, where two critics of equal standalone accuracy differ by $3.4$ points in EoT accuracy. \emph{(iii) Not redundant with internal deliberation.} The benefit survives even for a reasoner that already ``thinks'' at length: Kimi K2-Thinking gains $+9$ on GPQA ($33.3{\to}42.3$) from an Opus cross-critic, so external decorrelated critique adds something a model's own extended reasoning does not. (A full seven-critic sweep confirming Opus is best a priori on every benchmark appears in Appendix~\ref{app:sweep}.)

\paragraph{Composing on a stronger initializer.}
Since the residual gap to debate on AIME is set by the initializer, we swap the CoT initializer for ToT~\citep{yao2023tree} under the \emph{same} EoT loop and Opus critic (Table~\ref{tab:bestconfig}, last two rows). The lift is large and entirely attributable to the initializer: it raises AIME-2024 from $73.3$ to $93.3$ (Qwen-only debate: $83.3$), at the cost of ToT's tree search; its gain over ToT alone is not significant ($p{=}0.29$; Appendix~\ref{app:significance}). The gain requires the \emph{cross-model} critic: EoT on a ToT initializer with \emph{self}-critique \emph{degrades} ToT (GPQA $35.4{\to}27.8$; Table~\ref{tab:sweep-tot}), as the decorrelation thesis predicts, since a constructive search's errors are systematic. Nor is the gain single-reasoner: the recipe holds on DeepSeek V3.2 and on a third initializer, GoT (Appendix~\ref{app:composition}).

\paragraph{One recipe across four domains.}
The gains hold across all four domains (Table~\ref{tab:bestconfig}, right columns). On HumanEval an Opus critic lifts Qwen3-235B from $93.9$ to $97.6$. On the \emph{inductive} benchmarks (MuSiQue, ARC-Challenge) the strict attacker, built for deductive proofs, objects that a factually correct answer is not \emph{provable} from the context, a soundness violation that sinks self-play EoT (MuSiQue $70.7{\to}60.0$). A \emph{verification} mode, used only on these two benchmarks, in which the critic re-solves and objects only on disagreement, fixes this: MuSiQue reaches $74.7$ (Qwen)/$77.0$ (DeepSeek) and ARC-Challenge $98.3$/$98.0$, matching or beating every baseline on both reasoners (Appendix~\ref{app:notricks}).

\paragraph{Compute.}
The \emph{initializer} largely sets EoT's cost. With a CoT initializer, cross-model EoT is among the cheaper iterative or multi-sample methods on AIME (Qwen3-235B: $43$K tokens per problem, vs.\ $43$K for multi-round self-correction, $60$K for debate, $58$K for self-consistency and $59$K for best-of-$N$); with the ToT initializer, tree search dominates the budget (Figure~\ref{fig:pareto}). Because EoT refines a single trajectory, its cost adapts to difficulty, and the cross-model critic is cheaper than self-play ($43$K vs.\ $49$K): better objections converge in fewer rounds.

\paragraph{Expanded-cap comparison with measured cost and error overlap.}
\label{sec:expandedcap}
We re-ran the core comparisons with a $30$K output-token cap per call on $290$ competition-math problems (AIME 2024, AIME 2025, HMMT February 2025, and a fixed sample of $200$ OlympiadBench problems; Table~\ref{tab:expandedcap}, details in Appendix~\ref{app:expandedcap}). With a self-critic, EoT improves over CoT by $+4.5$ [$+1.4$, $+7.6$] and over Self-Refine~\citep{madaan2023selfrefine} by $+3.4$ [$+0.7$, $+6.6$]; its difference from debate ($-1.0$ [$-3.8$, $+1.4$]) is not significant, at $60\%$ of debate's tokens. With the same Opus critic, its differences from Self-Refine and Qwen--Opus debate ($-0.3$ each) are not significant, at about $60\%$ of their cost. Restricting Opus to identifying errors removes most of its gain (EoT $81.4$), so most of the strong-critic gain is corrective information, whereas the self-critic, whose objections mostly only locate errors, still gives $+4.5$. Three critics weaker than the reasoner alone ($73.8$--$76.6$ vs.\ $80.3$) still improve it significantly ($+2.4$ to $+5.9$). Two of them have equal standalone accuracy ($76.6$): Sonnet 4.6, whose errors overlap less with the reasoner's ($\phi{=}0.42$ vs.\ $0.63$), is $+3.4$ [$+1.0$, $+6.2$] better than Qwen3-Next-80B, consistent with error overlap mattering beyond strength. A much weaker critic can hurt: with Opus as reasoner and Qwen3-235B as critic, accuracy falls from $91.0$ to $88.3$.

\paragraph{The three predicted failure modes, observed.}
Our theory predicts that violating soundness, completeness, or contractivity yields a distinct, observable pathology. We find all three, and the cross-model critic suppresses the first two. \emph{(i) Soundness violations (divergence).} A spurious objection drives a revision away from a correct answer, the ``overthinking'' regime. Under self-play this dominates on inductive QA: on MuSiQue the same-family critic broke $38$ initially-correct answers while fixing only $6$ (net $-32$), objecting to valid retrieved facts. A cross-model critic inverts the ledger ($18$ fixed, $12$ broken, net $+6$), and switching to the verification-style attacker, which objects only when its own independent solve disagrees, nearly eliminates the spurious breaks ($13$ fixed, $1$ broken), driving the soundness defect $\epsilon$ toward zero. \emph{(ii) Completeness violations (premature convergence).} The attacker concedes on a wrong answer: the dominant error on competition math, what self-critique cannot escape and a stronger critic removes. \emph{(iii) Contractivity violations (oscillation).} A revision trades one flaw for another and the answer cycles, which we detect and resolve by majority vote. Oscillation concentrates on GPQA, where objections are perpetually regenerable, and is the residual failure a single critic does not fully remove.

\begin{figure}[t]
\centering
\includegraphics[width=0.92\linewidth]{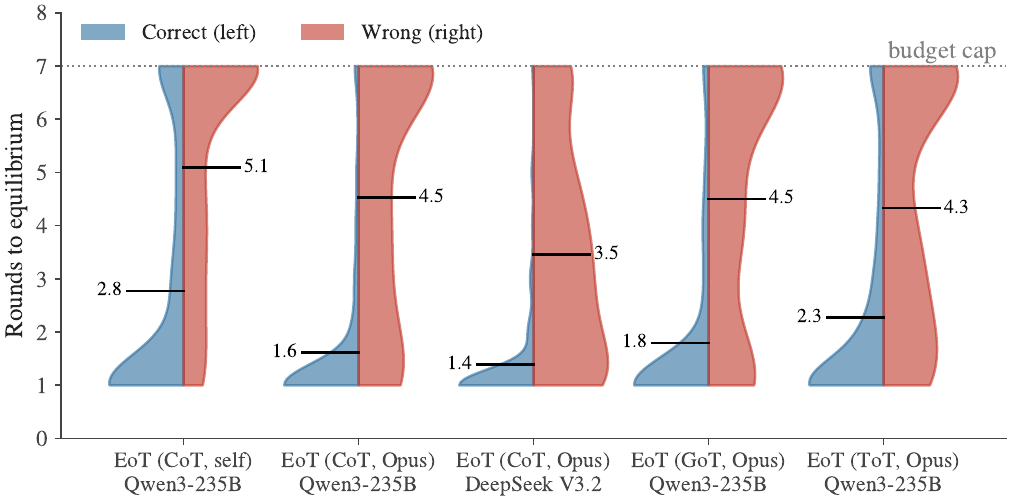}
\caption{Rounds-to-equilibrium split by correctness across five EoT configurations (split violins: correct in blue on the left, wrong in red on the right; black bars are means). The separation is direction-consistent for every initializer, critic, and reasoner: correct answers concede fast (means $1.4$--$2.8$, mode at~$1$) while wrong answers iterate far longer and pile up at the budget cap (means $3.5$--$5.1$). Fixed-budget baselines cannot produce such a distribution.}
\label{fig:violin}
\end{figure}

\paragraph{Convergence speed is a free difficulty signal.}
Because easy problems concede on the first attack and hard ones iterate, rounds-to-equilibrium is an inference-time difficulty estimate available \emph{before} the gold answer is known. Splitting the round distribution by final correctness (Figure~\ref{fig:violin}) shows the signal holds across initializers (CoT, GoT, ToT), critics (self, Opus), and reasoners: correct answers concede fast (per-configuration means $1.4$--$2.8$, $55$--$84\%$ on the first attack) while wrong answers iterate roughly twice as long and pile up at the budget cap. Pooling all $4{,}800$ traces, accuracy is $93.4\%$ among problems that concede by round~$1$ versus $51.1\%$ among those that exhaust the budget: a $42$-point spread from round count alone (AUC $0.78$; Appendix~\ref{app:convergence-speed}). Only EoT produces such a distribution, since fixed-budget baselines spend the same compute on every problem, so it yields a free triage rule: route problems that fail to concede within $k$ rounds to a stronger model or human.

\section{Conclusion}
\label{sec:conclusion}

We introduce Equilibrium of Thoughts, which reframes LLM reasoning from construction to stabilization: the output is the answer the critic no longer objects to, the reasoning equilibrium. The method is simple (one loop, two prompts) and theoretically motivated by fixed-point, argumentation, and game-theoretic ideas, with explicit conditions for its convergence and accuracy properties. Its empirical lesson is sharper than ``iterate and probe.'' Self-critique helps, but larger gains require a critic that is both reliable and able to identify errors the reasoner misses, and with a strong cross-family one a single refined trajectory is competitive with multi-agent debate at lower cost across math, science, code, and multi-hop QA, the only adjustment being that on \emph{inductive} retrieved-fact tasks the critic re-solves and objects only on disagreement (in place of attacking the derivation), so shared correct knowledge is not argued away. As cross-model adversarial critique, EoT subsumes CoT, self-correction, and debate as special cases and turns convergence speed into a free difficulty signal. The actionable insight: instead of asking a model ``is my answer good?'', ask a \emph{different} model to break it.

\paragraph{Limitations.} EoT's ceiling is set by the critic: where even a frontier cross-family critic finds no genuine flaw, premature convergence persists, and where objections are perpetually regenerable, oscillation does. Its largest gains need a second model whose errors differ from the reasoner's, which a single-model deployment cannot provide, though the effect is not contingent on closed models: an \emph{open} cross-family critic (DeepSeek V3.2) already captures much of the gain ($+7.5$ on GPQA over self-attack), so it reproduces with open weights. With CoT or GoT initializers its inference cost is $2$--$13\times$ a single CoT call, and in the expanded-cap comparison a self-critic EoT uses fewer measured tokens than self-consistency and multi-agent debate. When the stronger model can simply be used as the solver, doing so is cheaper than using it as EoT's critic at similar accuracy; EoT's value lies in improving a given reasoner, and a critic less reliable than the reasoner can hurt. Finally, on problems whose entire initial \emph{approach} is wrong, so that no local repair suffices, refining a single trajectory is weaker than exploring alternatives, a gap we leave to future work combining cross-model critique with exploration. A broader-impact note on EoT as training-free red-teaming is in Appendix~\ref{app:safety}.

\subsection*{AI use statement}
In this work, we used generative AI tools for designing or providing feedback on research methodology or experiments, implementing methods, and interpreting results. We have not used generative AI tools for generating synthetic data sets, developing theoretical models or conceptual frameworks, formulating mathematical claims, providing critical ingredients for proving mathematical claims, assisting in the writing of proofs, or proposing or refining hypotheses. Assisting with translation, cleaning and reformatting datasets, and supporting qualitative and thematic data analysis are not applicable to this work. Additionally, we used generative AI tools for editing the paper to improve readability and for identifying relevant literature. We have reviewed all AI-assisted work. LLM-generated code was verified and tested for correctness, AI-suggested interpretations were checked against outputs, and AI-identified references were verified against their source records. We take responsibility for the final content of this work, including text, claims or artifacts produced with the aid of generative AI.

\subsection*{Reproducibility Statement}

EoT is implemented entirely through prompting: no fine-tuning, custom architectures, or additional training is required. The complete loop is specified as pseudocode (Algorithm~\ref{alg:eot}) with the two verbatim prompt templates (attack and revise), and the oscillation-detection and majority-resolution rules are given formally in Appendix~\ref{app:prompts}. The prompt variants for every baseline and ablation (lenient/strict/factual/verification-style attackers, the domain prompt of Appendix~\ref{app:notricks}) are documented alongside, including the verbatim \texttt{verify} template (Appendix~\ref{app:prompts}) used for the inductive benchmarks. All experiments use publicly available benchmarks (GSM8K, MATH-500, AIME 2024/2025, GPQA, HumanEval, MuSiQue, and ARC-Challenge) with their splits and per-experiment problem counts in \S\ref{sec:experiments} and Appendix~\ref{app:setup}, and grading is performed by \texttt{math\_verify}~\citep{mathverify} for math, unit-test execution for code, and exact match for MCQ as described in \S\ref{sec:experiments}. Unless otherwise noted, all runs cap iterations at $K{=}7$ with the strict attacker (the verification-style attacker on the inductive benchmarks MuSiQue and ARC-Challenge; \S\ref{sec:results}) and revision history enabled, use greedy decoding (temperature $0$) for deterministic components and temperature $0.7$ for the sampling baselines (self-consistency, best-of-$N$, debate), and report measured token usage for every method (Appendix~\ref{app:compute}). The expanded-cap experiments (\S\ref{sec:expandedcap}, Appendix~\ref{app:expandedcap}) use a $30$K-token output cap per call, with Qwen3-235B served locally with SGLang (costed at a representative public list price for hosted access) and the other models accessed through hosted APIs. The equilibrium-uniqueness study additionally samples at temperature $0.9$ across fixed seeds (\S\ref{sec:experiments}). We report the exact model versions used (Qwen3-32B, Qwen3-Next-80B, Qwen3-235B, DeepSeek V3.2, Kimi K2-Thinking, Claude Haiku 4.5, Claude Sonnet 4.6, Claude Opus 4.8), all accessed through a hosted inference API. As with any hosted model, exact outputs may shift across provider-side model updates. We therefore document all prompts, configurations, decoding settings, and statistical procedures (the bootstrap protocol of Appendix~\ref{app:significance}) needed to reproduce our protocol independent of a specific endpoint, and note that the central decorrelation effect reproduces with an \emph{open} cross-family critic (DeepSeek V3.2), so it does not depend on access to any proprietary model.

\bibliography{nliu}

@inproceedings{wei2022chain,
  title={Chain-of-Thought Prompting Elicits Reasoning in Large Language Models},
  author={Wei, Jason and Wang, Xuezhi and Schuurmans, Dale and Bosma, Maarten and Ichter, Brian and Xia, Fei and Chi, Ed and Le, Quoc and Zhou, Denny},
  booktitle={Advances in Neural Information Processing Systems},
  year={2022}
}

@inproceedings{yao2023tree,
  title={Tree of Thoughts: Deliberate Problem Solving with Large Language Models},
  author={Yao, Shunyu and Yu, Dian and Zhao, Jeffrey and Shafran, Izhak and Griffiths, Thomas L. and Cao, Yuan and Narasimhan, Karthik},
  booktitle={Advances in Neural Information Processing Systems},
  year={2023}
}

@inproceedings{besta2024got,
  title={Graph of Thoughts: Solving Elaborate Problems with Large Language Models},
  author={Besta, Maciej and Blach, Nils and Kubicek, Ales and Gerstenberger, Robert and Podstawski, Michal and Gianinazzi, Lukas and Gajda, Joanna and Lehmann, Tomasz and Niewiadomski, Hubert and Nyczyk, Piotr and Hoefler, Torsten},
  booktitle={Proceedings of the AAAI Conference on Artificial Intelligence},
  year={2024}
}

@article{besta2025demystifying,
  title={Demystifying Chains, Trees, and Graphs of Thoughts},
  author={Besta, Maciej and Memedi, Florim and Zhang, Zhenyu and Gerstenberger, Robert and Piao, Guangyuan and Blach, Nils and Nyczyk, Piotr and Copik, Marcin and Kwa{\'s}niewski, Grzegorz and M{\"u}ller, J{\"u}rgen and Gianinazzi, Lukas and Kubicek, Ales and Niewiadomski, Hubert and O'Mahony, Aidan and Mutlu, Onur and Hoefler, Torsten},
  journal={IEEE Transactions on Pattern Analysis and Machine Intelligence},
  volume={47},
  number={12},
  pages={10967--10989},
  year={2025}
}

@inproceedings{wang2023selfconsistency,
  title={Self-Consistency Improves Chain of Thought Reasoning in Language Models},
  author={Wang, Xuezhi and Wei, Jason and Schuurmans, Dale and Le, Quoc and Chi, Ed and Narang, Sharan and Chowdhery, Aakanksha and Zhou, Denny},
  booktitle={International Conference on Learning Representations},
  year={2023}
}

@inproceedings{shinn2023reflexion,
  title={Reflexion: Language Agents with Verbal Reinforcement Learning},
  author={Shinn, Noah and Cassano, Federico and Gopinath, Ashwin and Narasimhan, Karthik and Yao, Shunyu},
  booktitle={Advances in Neural Information Processing Systems},
  year={2023}
}

@inproceedings{huang2023selfcorrection,
  title={Large Language Models Cannot Self-Correct Reasoning Yet},
  author={Huang, Jie and Chen, Xinyun and Mishra, Swaroop and Zheng, Huaixiu Steven and Yu, Adams Wei and Song, Xinying and Zhou, Denny},
  booktitle={International Conference on Learning Representations},
  year={2024}
}

@article{kamoi2024selfcorrection,
  title={When Can {LLMs} Actually Correct Their Own Mistakes? A Critical Survey of Self-Correction of {LLMs}},
  author={Kamoi, Ryo and Zhang, Yusen and Zhang, Nan and Han, Jiawei and Zhang, Rui},
  journal={Transactions of the Association for Computational Linguistics},
  volume={12},
  pages={1417--1440},
  year={2024}
}

@inproceedings{du2024debate,
  title={Improving Factuality and Reasoning in Language Models through Multiagent Debate},
  author={Du, Yilun and Li, Shuang and Torralba, Antonio and Tenenbaum, Joshua B. and Mordatch, Igor},
  booktitle={International Conference on Machine Learning},
  year={2024}
}

@inproceedings{liang2023encouraging,
  title={Encouraging Divergent Thinking in Large Language Models through Multi-Agent Debate},
  author={Liang, Tian and He, Zhiwei and Jiao, Wenxiang and Wang, Xing and Wang, Yan and Wang, Rui and Yang, Yujiu and Shi, Shuming and Tu, Zhaopeng},
  booktitle={Proceedings of the Conference on Empirical Methods in Natural Language Processing},
  year={2024}
}

@inproceedings{snell2025scaling,
  title={Scaling {LLM} Test-Time Compute Optimally Can be More Effective than Scaling Parameters for Reasoning},
  author={Snell, Charlie and Lee, Jaehoon and Xu, Kelvin and Kumar, Aviral},
  booktitle={International Conference on Learning Representations},
  year={2025}
}

@inproceedings{sprague2024cot,
  title={To {CoT} or not to {CoT}? Chain-of-thought helps mainly on math and symbolic reasoning},
  author={Sprague, Zayne and Yin, Fangcong and Rodriguez, Juan Diego and Jiang, Dongwei and Wadhwa, Manya and Singhal, Prasann and Zhao, Xinyu and Ye, Xi and Mahowald, Kyle and Durrett, Greg},
  booktitle={International Conference on Learning Representations},
  year={2025}
}

@article{muennighoff2025s1,
  title={s1: Simple Test-Time Scaling},
  author={Muennighoff, Niklas and Yang, Zitong and Shi, Weijia and Li, Xiang Lisa and Fei-Fei, Li and Hajishirzi, Hannaneh and Zettlemoyer, Luke and Liang, Percy and Cand{\`e}s, Emmanuel and Hashimoto, Tatsunori},
  journal={arXiv preprint arXiv:2501.19393},
  year={2025}
}

@inproceedings{sui2025metareasoner,
  title={Meta-Reasoner: Dynamic Guidance for Optimized Inference-time Reasoning in Large Language Models},
  author={Sui, Yuan and He, Yufei and Cao, Tri and Han, Simeng and Chen, Yulin and Hooi, Bryan},
  booktitle={Proceedings of the Annual Meeting of the Association for Computational Linguistics},
  year={2026}
}

@article{xiang2025metacot,
  title={Towards System 2 Reasoning in {LLMs}: Learning How to Think With Meta Chain-of-Thought},
  author={Xiang, Violet and Snell, Charlie and Gandhi, Kanishk and Albalak, Alon and Singh, Anikait and Blagden, Chase and Phung, Duy and Rafailov, Rafael and Lile, Nathan and Mahan, Dakota and Castricato, Louis and Franken, Jan-Philipp and Haber, Nick and Finn, Chelsea},
  journal={arXiv preprint arXiv:2501.04682},
  year={2025}
}

@article{gao2024metareasoning,
  title={Meta Reasoning for Large Language Models},
  author={Gao, Peizhong and Xie, Ao and Mao, Shaoguang and Wu, Wenshan and Xia, Yan and Mi, Haipeng and Wei, Furu},
  journal={arXiv preprint arXiv:2406.11698},
  year={2024}
}

@inproceedings{shen2025dast,
  title={{DAST}: Difficulty-Adaptive Slow-Thinking for Large Reasoning Models},
  author={Shen, Yi and Zhang, Jian and Huang, Jieyun and Shi, Shuming and Zhang, Wenjing and Yan, Jiangze and Wang, Ning and Wang, Kai and Liu, Zhaoxiang and Lian, Shiguo},
  booktitle={Proceedings of the Conference on Empirical Methods in Natural Language Processing: Industry Track},
  year={2025}
}

@article{zhou2026overthinking,
  title={When More Thinking Hurts: Overthinking in LLM Test-Time Compute Scaling},
  author={Zhou, Shu and Ling, Rui and Chen, Junan and Wang, Xin and Fan, Tao and Wang, Hao},
  journal={arXiv preprint arXiv:2604.10739},
  year={2026}
}

@article{wang2026mirror,
  title={{MIRROR}: A Hierarchical Benchmark for Metacognitive Calibration in Large Language Models},
  author={Wang, Jason Z},
  journal={arXiv preprint arXiv:2604.19809},
  year={2026}
}

@article{singh2026introspect,
  title={Can {LLMs} Introspect? A Reality Check},
  author={Singh, Shashwat and Linzen, Tal and Ravfogel, Shauli},
  journal={arXiv preprint arXiv:2605.26242},
  year={2026}
}

@article{moran2026metacognition,
  title={{LLMs} Show No Signs of Individuated Metacognition},
  author={Moran, M. and Whiting, Mark},
  journal={arXiv preprint arXiv:2605.24299},
  year={2026}
}

@article{dung1995acceptability,
  title={On the Acceptability of Arguments and its Fundamental Role in Nonmonotonic Reasoning, Logic Programming and $n$-Person Games},
  author={Dung, Phan Minh},
  journal={Artificial Intelligence},
  volume={77},
  number={2},
  pages={321--357},
  year={1995}
}

@book{osborne1994gametheory,
  title={A Course in Game Theory},
  author={Osborne, Martin J. and Rubinstein, Ariel},
  publisher={MIT Press},
  year={1994}
}

@article{tarski1955fixedpoint,
  title={A Lattice-Theoretical Fixpoint Theorem and its Applications},
  author={Tarski, Alfred},
  journal={Pacific Journal of Mathematics},
  volume={5},
  number={2},
  pages={285--309},
  year={1955}
}

@article{banach1922operations,
  title={Sur les op{\'e}rations dans les ensembles abstraits et leur application aux {\'e}quations int{\'e}grales},
  author={Banach, Stefan},
  journal={Fundamenta Mathematicae},
  volume={3},
  pages={133--181},
  year={1922}
}

@inproceedings{sel2024aot,
  title={Algorithm of Thoughts: Enhancing Exploration of Ideas in Large Language Models},
  author={Sel, Bilgehan and Al-Tawaha, Ahmad and Khattar, Vanshaj and Jia, Ruoxi and Jin, Ming},
  booktitle={International Conference on Machine Learning},
  year={2024}
}

@inproceedings{yang2024bot,
  title={Buffer of Thoughts: Thought-Augmented Reasoning with Large Language Models},
  author={Yang, Ling and Yu, Zhaochen and Zhang, Tianjun and Cao, Shiyi and Xu, Minkai and Zhang, Wentao and Gonzalez, Joseph E. and Cui, Bin},
  booktitle={Advances in Neural Information Processing Systems},
  year={2024}
}

@article{deepseek2025r1,
  title={{DeepSeek-R1}: Incentivizing Reasoning Capability in {LLMs} via Reinforcement Learning},
  author={{DeepSeek-AI}},
  journal={arXiv preprint arXiv:2501.12948},
  year={2025}
}

@inproceedings{lightman2023verify,
  title={Let's Verify Step by Step},
  author={Lightman, Hunter and Kosaraju, Vineet and Burda, Yura and Edwards, Harri and Baker, Bowen and Lee, Teddy and Leike, Jan and Schulman, John and Sutskever, Ilya and Cobbe, Karl},
  booktitle={International Conference on Learning Representations},
  year={2024}
}

@article{pandey2025agot,
  title={Adaptive Graph of Thoughts: Test-Time Adaptive Reasoning Unifying Chain, Tree, and Graph Structures},
  author={Pandey, Tushar and Ghukasyan, Ara and Goktas, Oktay and Radha, Santosh Kumar},
  journal={arXiv preprint arXiv:2502.05078},
  year={2025}
}

@article{hao2026rlot,
  title={{RL} of Thoughts: Navigating {LLM} Reasoning with Inference-time Reinforcement Learning},
  author={Hao, Qianyue and Li, Sibo and Yuan, Jian and Li, Yong},
  journal={arXiv preprint arXiv:2505.14140},
  year={2025}
}

@article{fricke2026fot,
  title={Framework of Thoughts: A Foundation Framework for Dynamic and Optimized Reasoning based on Chains, Trees, and Graphs},
  author={Fricke, Felix and Malberg, Simon and Groh, Georg},
  journal={arXiv preprint arXiv:2602.16512},
  year={2026}
}

@article{cobbe2021gsm8k,
  title={Training Verifiers to Solve Math Word Problems},
  author={Cobbe, Karl and Kosaraju, Vineet and Bavarian, Mohammad and Chen, Mark and Jun, Heewoo and Kaiser, Lukasz and Plappert, Matthias and Tworek, Jerry and Hilton, Jacob and Nakano, Reiichiro and Hesse, Christopher and Schulman, John},
  journal={arXiv preprint arXiv:2110.14168},
  year={2021}
}

@inproceedings{hendrycks2021math,
  title={Measuring Mathematical Problem Solving With the {MATH} Dataset},
  author={Hendrycks, Dan and Burns, Collin and Kadavath, Saurav and Arora, Akul and Basart, Steven and Tang, Eric and Song, Dawn and Steinhardt, Jacob},
  booktitle={Advances in Neural Information Processing Systems},
  year={2021}
}

@inproceedings{rein2024gpqa,
  title={{GPQA}: A Graduate-Level {Google-Proof} Q\&A Benchmark},
  author={Rein, David and Hou, Betty Li and Stickland, Asa Cooper and Petty, Jackson and Pang, Richard Yuanzhe and Dirani, Julien and Michael, Julian and Bowman, Samuel R.},
  booktitle={Conference on Language Modeling},
  year={2024}
}

@misc{aime2024,
  title={American Invitational Mathematics Examination ({AIME}) 2024--2025},
  author={{Mathematical Association of America}},
  year={2025}
}

@article{trivedi2022musique,
  title={{MuSiQue}: Multihop Questions via Single-hop Question Composition},
  author={Trivedi, Harsh and Balasubramanian, Niranjan and Khot, Tushar and Sabharwal, Ashish},
  journal={Transactions of the Association for Computational Linguistics},
  volume={10},
  pages={539--554},
  year={2022}
}

@article{clark2018arc,
  title={Think you have Solved Question Answering? Try {ARC}, the {AI2} Reasoning Challenge},
  author={Clark, Peter and Cowhey, Isaac and Etzioni, Oren and Khot, Tushar and Sabharwal, Ashish and Schoenick, Carissa and Tafjord, Oyvind},
  journal={arXiv preprint arXiv:1803.05457},
  year={2018}
}

@book{popper1963conjectures,
  title={Conjectures and Refutations: The Growth of Scientific Knowledge},
  author={Popper, Karl},
  publisher={Routledge},
  year={1963}
}

@book{lakatos1976proofs,
  title={Proofs and Refutations: The Logic of Mathematical Discovery},
  author={Lakatos, Imre},
  publisher={Cambridge University Press},
  year={1976}
}

@article{nye2021scratchpad,
  title={Show Your Work: Scratchpads for Intermediate Computation with Language Models},
  author={Nye, Maxwell and Andreassen, Anders Johan and Gur-Ari, Guy and Michalewski, Henryk and Austin, Jacob and Bieber, David and Dohan, David and Lewkowycz, Aitor and Bosma, Maarten and Luan, David and Sutton, Charles and Odena, Augustus},
  journal={arXiv preprint arXiv:2112.00114},
  year={2021}
}

@article{sinha2026nash,
  title={A Nash Equilibrium Framework for Training-Free Multimodal Step Verification},
  author={Sinha, Rohit and Tilaganji, Kunal and Ganu, Tanuja and Natarajan, Nagarajan and Sharma, Amit and Balasubramanian, Vineeth N.},
  journal={arXiv preprint arXiv:2605.20033},
  year={2026}
}

@misc{mathverify,
  title        = {Math-Verify: Math Verification Library},
  author       = {Kydl{\'\i}{\v{c}}ek, Hynek},
  year         = {2025},
  howpublished = {\url{https://github.com/huggingface/math-verify}},
  note         = {Open-source LaTeX/expression equivalence checker used by lighteval}
}

@article{chen2021humaneval,
  title={Evaluating Large Language Models Trained on Code},
  author={Chen, Mark and Tworek, Jerry and Jun, Heewoo and Yuan, Qiming and Pinto, Henrique Ponde de Oliveira and Kaplan, Jared and Edwards, Harri and Burda, Yuri and Joseph, Nicholas and Brockman, Greg and Ray, Alex and Puri, Raul and Krueger, Gretchen and Petrov, Michael and Khlaaf, Heidy and Sastry, Girish and Mishkin, Pamela and Chan, Brooke and Gray, Scott and Ryder, Nick and Pavlov, Mikhail and Power, Alethea and Kaiser, Lukasz and Bavarian, Mohammad and Winter, Clemens and Tillet, Philippe and Such, Felipe Petroski and Cummings, Dave and Plappert, Matthias and Chantzis, Fotios and Barnes, Elizabeth and Herbert-Voss, Ariel and Guss, William Hebgen and Nichol, Alex and Paino, Alex and Tezak, Nikolas and Tang, Jie and Babuschkin, Igor and Balaji, Suchir and Jain, Shantanu and Saunders, William and Hesse, Christopher and Carr, Andrew N. and Leike, Jan and Achiam, Josh and Misra, Vedant and Morikawa, Evan and Radford, Alec and Knight, Matthew and Brundage, Miles and Murati, Mira and Mayer, Katie and Welinder, Peter and McGrew, Bob and Amodei, Dario and McCandlish, Sam and Sutskever, Ilya and Zaremba, Wojciech},
  journal={arXiv preprint arXiv:2107.03374},
  year={2021}
}

@inproceedings{madaan2023selfrefine,
  title     = {Self-Refine: Iterative Refinement with Self-Feedback},
  author    = {Madaan, Aman and Tandon, Niket and Gupta, Prakhar and Hallinan, Skyler and Gao, Luyu and Wiegreffe, Sarah and Alon, Uri and Dziri, Nouha and Prabhumoye, Shrimai and Yang, Yiming and Gupta, Shashank and Majumder, Bodhisattwa Prasad and Hermann, Katherine and Welleck, Sean and Yazdanbakhsh, Amir and Clark, Peter},
  booktitle = {Advances in Neural Information Processing Systems},
  year      = {2023}
}

@article{xi2024critique,
  title   = {Enhancing {LLM} Reasoning via Critique Models with Test-Time and Training-Time Supervision},
  author  = {Xi, Zhiheng and Yang, Dingwen and Huang, Jixuan and Tang, Jiafu and Li, Guanyu and Ding, Yiwen and He, Wei and Hong, Boyang and Do, Shihan and Zhan, Wenyu and Wang, Xiao and Zheng, Rui and Ji, Tao and Shi, Xiaowei and Zhai, Yitao and Weng, Rongxiang and Wang, Jingang and Cai, Xunliang and Gui, Tao and Wu, Zuxuan and Zhang, Qi and Qiu, Xipeng and Huang, Xuanjing and Jiang, Yu-Gang},
  journal = {arXiv preprint arXiv:2411.16579},
  year    = {2024}
}

@article{bai2022constitutional,
  title   = {Constitutional {AI}: Harmlessness from {AI} Feedback},
  author  = {Bai, Yuntao and Kadavath, Saurav and Kundu, Sandipan and Askell, Amanda and Kernion, Jackson and Jones, Andy and Chen, Anna and Goldie, Anna and Mirhoseini, Azalia and McKinnon, Cameron and others},
  journal = {arXiv preprint arXiv:2212.08073},
  year    = {2022}
}

@article{liu2026llms,
  title={LLMs as a Jury: Cross-Model Consensus Can Outperform Process Reward Models for LLM Reasoning},
  author={Liu, Ning},
  journal={arXiv preprint arXiv:2607.10139},
  year={2026}
}

@article{liu2026track,
  title={Track, Rank, Crack: Epistemic Working Memory Scales Multi-Hop Reasoning in Language Agents},
  author={Liu, Ning},
  journal={arXiv preprint arXiv:2607.12267},
  year={2026}
}

@misc{liu2026onemodel,
  author       = {Ning Liu},
  title        = {One Model, Many Minds: Strategy-Diversified Reasoning Is a Cross-Model Ensemble in Disguise},
  year         = {2026},
  note         = {ICLR 2027 submission},
  url          = {https://openreview.net/forum?id=A8fKFiZMnu}
}

@inproceedings{liu2027scalinglaws,
  author       = {Ning Liu},
  title        = {Scaling Laws for Latent Reasoning: How Test-Time Compute Tracks Circuit Depth},
  booktitle    = {The Fourteenth International Conference on Learning Representations (ICLR)},
  year         = {2027},
  url          = {https://openreview.net/forum?id=cnkL9N9iiM}
}

@inproceedings{liu2027redraft,
  author       = {Ning Liu},
  title        = {ReDraft: Your Verifier Is Secretly a Depth Supervisor for Recurrent Speculative Decoding},
  booktitle    = {The Fourteenth International Conference on Learning Representations (ICLR)},
  year         = {2027},
  url          = {https://openreview.net/forum?id=uu9k80L7nK}
}
\bibliographystyle{iclr2026_conference}

\appendix

\section{Algorithm and Prompt Templates}
\label{app:prompts}

\begin{algorithm}[H]
\caption{Equilibrium of Thoughts}
\label{alg:eot}
\begin{algorithmic}[1]
\REQUIRE Problem $P$, max iterations $K$, reasoner $\mathcal{R}$, critic $\mathcal{C}$ (may equal $\mathcal{R}$ for self-play)
\ENSURE Answer, termination status, objection history
\STATE $a_0 \leftarrow \mathcal{R}.\text{generate}(P)$ \COMMENT{Initial answer (or any initializer's output)}
\STATE $H \leftarrow [\,]$ \COMMENT{Ordered list of prior objections}
\FOR{$i = 0, 1, \ldots, K-1$}
    \STATE $o_i \leftarrow \mathcal{C}.\text{attack}(P, a_i)$ \COMMENT{Single strongest objection, or concede}
    \IF{$o_i = \bot$}
        \RETURN $a_i$, \textsc{Concession}, $H$ \COMMENT{Critic-accepted answer}
    \ENDIF
    \STATE $a_{i+1} \leftarrow \mathcal{R}.\text{revise}(P, a_i, o_i, H)$ \COMMENT{Reviser sees prior objections}
    \STATE $H \leftarrow H \,\Vert\, [o_i]$ \COMMENT{Append, preserving order}
    \IF{$\text{answer}(a_{i+1}) \neq \text{answer}(a_i)$ \AND $\text{answer}(a_{i+1}) \in \{\text{answer}(a_0), \ldots, \text{answer}(a_{i-1})\}$}
        \RETURN $\text{majority}(a_0, \ldots, a_{i+1})$, \textsc{Oscillation}, $H$ \COMMENT{Cycle detected}
    \ENDIF
    \IF{$\text{answer}(a_{i+1}) = \text{answer}(a_i)$ \AND $\text{sim}(a_i, a_{i+1}) \geq 0.95$}
        \RETURN $a_{i+1}$, \textsc{NoChange}, $H$ \COMMENT{Revision left the answer unchanged}
    \ENDIF
\ENDFOR
\RETURN $a_K$, \textsc{Budget}, $H$ \COMMENT{Round cap reached}
\end{algorithmic}
\end{algorithm}

Here $\text{answer}(\cdot)$ is the extracted final answer; $\text{sim}$ is the Jaccard similarity between the sets of sentences of the two solutions; and $\text{majority}$ returns the most frequent extracted answer among $a_0,\ldots,a_{i+1}$ (ties go to the answer that appeared first), represented by its most recent solution. The checks are applied in the order shown: concession, then cycle, then no change, then the round cap; a revision that keeps the previous answer is never treated as a cycle, and it stops as no change only if its text is also nearly identical; otherwise the loop continues. EoT uses two prompts, applied to any initializer's output. The attacker emits the single strongest objection or concedes, and the reviser addresses it while avoiding previously-fixed flaws.

\begin{promptbox}[Attack Template]
You are a rigorous critic. Find the single strongest objection to the following answer.

Problem: \{P\}
Current answer and reasoning: \{$a_i$\}

Rules:
- Identify a SPECIFIC flaw (not vague doubt)
- The flaw must be LOGICAL (not stylistic)
- If no genuine flaw exists, respond: "NO VALID OBJECTION"
- State your confidence: [HIGH / MEDIUM / LOW]

Your strongest objection:
\end{promptbox}

\begin{promptbox}[Revision Template]
Your previous answer was challenged with a valid objection.

Problem: \{P\}
Your answer: \{$a_i$\}
Objection: \{$o_i$\}
Previously fixed issues (do NOT regress): \{$H$\}

Produce a revised answer that:
1. Directly addresses this specific objection
2. Does not reintroduce any previously-fixed issues
3. Maintains whatever was correct in the previous answer

Revised answer and reasoning:
\end{promptbox}

\paragraph{Verification-style attacker (inductive benchmarks).} On the inductive benchmarks (MuSiQue, ARC-Challenge) the default strict attacker misfires by objecting that a factually-correct answer is not \emph{provable} from the retrieved context, a spurious objection that breaks correct answers (Appendix~\ref{app:notricks}). There we replace the attack prompt with the \texttt{verify} template below: the critic independently re-solves the problem and raises an objection only if its own answer \emph{disagrees}. The revision template and the rest of the loop are unchanged. This keeps the attack adversarial (the objection is a concrete counter-answer) and cross-model, while letting the reasoner and critic's shared parametric knowledge stand when they agree.

\begin{promptbox}[Verify-Attack Template (inductive benchmarks)]
You are a rigorous solver acting as an independent checker. Do NOT trust the proposed answer's reasoning. Solve the problem yourself, from scratch, then compare.

Problem: \{P\}
Proposed answer under review: \{$a_i$\}

Steps:
1. Solve the problem yourself, independently, showing your own work.
2. Compare your result to the proposed answer.
3. If your independent answer DIFFERS, that discrepancy is the objection: state your answer and the specific step where the proposed reasoning goes wrong.
4. If your independent answer AGREES, respond with exactly: "NO VALID OBJECTION"

OBJECTION: [your independent answer and where the proposed reasoning errs]
FLAW TYPE: [arithmetic\_error | logical\_leap | missing\_case | wrong\_assumption | factual\_error | invalid\_step]
CONFIDENCE: [HIGH / MEDIUM / LOW]
\end{promptbox}

\paragraph{Oscillation detection (formal).} We flag oscillation when $\text{answer}(a_i)=\text{answer}(a_j)$ for some $j<i-1$ while $\text{answer}(a_i)\neq\text{answer}(a_{i-1})$, i.e.\ the extracted answer has returned to an earlier state after changing. On detection we stop and return the majority answer over the visited trajectory.

\section{Experimental Setup Details}
\label{app:setup}

\paragraph{Compute accounting.} We report the tokens \emph{measured} at run time for every method rather than nominal targets: Table~\ref{tab:compute-aime} for the main eight-benchmark setting (AIME, Qwen3-235B) and Table~\ref{tab:expandedcap} for the expanded-cap comparison, with list-price cost and sequential depth.

\begin{table}[ht]
\caption{Iteration and sampling settings per method (all token counts are measured; see Tables~\ref{tab:compute-aime} and~\ref{tab:expandedcap}).}
\label{tab:compute}
\centering
\small
\begin{tabular}{@{}lll@{}}
\toprule
\textbf{Method} & \textbf{Setting} & \textbf{What it buys} \\
\midrule
CoT (greedy) & 1 call & 1 answer \\
Self-Consistency & $k\in\{8,16\}$ samples & $k$ answers, majority vote \\
Self-Correction (multi) & up to $K{=}7$ check-and-revise rounds & 1 answer \\
Multi-Agent Debate & 2 agents, 3 rounds, judge & 1 answer \\
Best-of-N + verifier & $N{=}8$ samples, self-scored & 1 answer \\
Self-Refine & up to $K{=}7$ feedback rounds & 1 answer \\
\textbf{EoT (ours)} & up to $K{=}7$ attack--revise rounds & 1 answer, iteratively refined \\
\bottomrule
\end{tabular}
\end{table}

\paragraph{Ablations.} We sweep (1) iteration count (1, 2, 3, 5, 7, 10 rounds, locating where improvement plateaus; Appendix~\ref{app:acck}); (2) attack strength (lenient ``find any issue'', strict ``find the most devastating objection'', and an adaptive setting that escalates lenient${\to}$strict when objections stop landing; Appendix~\ref{app:ablations}); (3) granularity (answer-level vs.\ step-level; Appendix~\ref{app:ablations}); (4) revision history (prior objections shown to the reviser or not; Appendix~\ref{app:ablations}); (5) cross-model attacker (same vs.\ different model; \S\ref{sec:results}, Appendices~\ref{app:sweep} and~\ref{app:isolation}); (6) initialization sensitivity (whether the same problem run from $k$ initial answers reaches the same equilibrium; Appendix~\ref{app:uniqueness}); and (7) EoT on a reasoning model that already deliberates internally (Appendix~\ref{app:kimi}).

\paragraph{Metrics.} Beyond \emph{accuracy} (exact match for math, accuracy for MCQ, unit-test execution for code), we report \emph{convergence rounds} (mean iterations to equilibrium; Appendix~\ref{app:convergence-speed}), \emph{accuracy @ round $k$} (Appendix~\ref{app:acck}), \emph{tokens per problem} and the resulting accuracy-per-token Pareto frontier (Appendix~\ref{app:compute}), \emph{attack success rate} (fraction of attacks identifying a genuine flaw), \emph{convergence rate} (fraction reaching equilibrium within budget), \emph{oscillation rate} (fraction exhibiting cyclic behavior; the latter three diagnose the failure modes of \S\ref{sec:results}), and \emph{equilibrium consistency} (same answer from different initializations; Appendix~\ref{app:uniqueness}).

\section{Additional Results}
\label{app:results}

This appendix collects results that support the claims of the main text but are not on its critical path: self-play headroom, the capability-threshold scaling ladder, the full critic sweep, the no-tricks ablation, the GoT composition point, and per-method token accounting.

\subsection{Self-play EoT: gains track headroom}
\label{app:headroom}

Before introducing a cross-model critic, we characterize \emph{self-play} EoT (a model attacking its own answer) against its own greedy CoT (Table~\ref{tab:headroom}). The effect is governed by \emph{headroom}: on saturated benchmarks (GSM8K at $95$--$98\%$, AIME for Kimi at $100\%$) EoT cannot help and a mild overthinking penalty appears, whereas on unsaturated AIME it adds $+13$ to $+23$ points. Adversarial refinement amplifies a model in proportion to how far its first answer sits from correct, and, as \S\ref{sec:results} shows, self-play leaves a large gap to multi-agent baselines on hard problems that only a cross-model critic closes.

\begin{table}[ht]
\caption{Self-play EoT accuracy gain over CoT (percentage points). Gains concentrate on the unsaturated hard benchmark (AIME), while saturated benchmarks show none. Kimi's AIME is already $100\%$, leaving no headroom.}
\label{tab:headroom}
\centering\small
\begin{tabular}{@{}lcccc@{}}
\toprule
\textbf{Reasoner} & \textbf{GSM8K} & \textbf{MATH-500} & \textbf{GPQA} & \textbf{AIME} \\
\midrule
Qwen3-235B    & $-1.7$ & $+3.2$ & $-3.0$ & $\mathbf{+23.3}$ \\
DeepSeek V3.2 & $-1.0$ & $+0.6$ & $-4.0$ & $\mathbf{+20.0}$ \\
Kimi K2-Think & $-2.9$ & $+0.1$ & $+2.7$ & $+0.0$ \\
Claude Sonnet 4.6 & $+0.7$ & $+1.2$ & $+2.0$ & $\mathbf{+13.3}$ \\
\bottomrule
\end{tabular}
\end{table}

\subsection{Scaling: a capability threshold past which self-critique works}
\label{app:scaling}

Tracing self-play EoT up a size ladder (Qwen3-32B $\to$ Qwen3-Next-80B $\to$ Qwen3-235B) reveals a \emph{capability threshold} (Table~\ref{tab:scaling-full}). On AIME the self-play gain over CoT is $+0.0$, $+16.7$, $+23.3$ respectively: the 32B model is below a self-critique floor and gains nothing, while larger models, able to find some of their own flaws, gain steeply. On saturated MATH the methods are indistinguishable. The threshold is a property of the \emph{critic} more than the reasoner: the cross-model results of \S\ref{sec:results} show the same 32B reasoner, given a decorrelated critic, jumps from $+0$ to $+20$ on AIME (the same 32B critic ladder spans both AIME and GPQA in Figure~\ref{fig:ladder}). Scaling the reasoner and supplying a stronger critic are substitutable routes past the threshold.

\begin{table}[ht]
\caption{Full scaling ladder (self-play EoT vs.\ CoT and self-consistency). The self-play EoT gain on AIME emerges only past a capability threshold ($+0$ at 32B, $+16.7$ at 80B, $+23.3$ at 235B), and a decorrelated critic removes the threshold (\S\ref{sec:results}, Figure~\ref{fig:ladder}).}
\label{tab:scaling-full}
\centering\small
\begin{tabular}{@{}llccc@{}}
\toprule
\textbf{Reasoner} & \textbf{Method} & \textbf{AIME-24} & \textbf{GPQA} & \textbf{MATH-500} \\
\midrule
\multirow{3}{*}{Qwen3-32B}
 & CoT              & $30.0$ & $22.7$ & $87.0$ \\
 & Self-Consistency & $33.3$ & $19.2$ & $91.0$ \\
 & EoT (self)       & $30.0$ & $21.7$ & $85.0$ \\
\midrule
\multirow{3}{*}{Qwen3-Next-80B}
 & CoT              & $46.7$ & $25.3$ & $91.0$ \\
 & Self-Consistency & $46.7$ & $26.3$ & $93.0$ \\
 & EoT (self)       & $63.3$ & $24.2$ & $91.5$ \\
\midrule
\multirow{3}{*}{Qwen3-235B}
 & CoT              & $33.3$ & $28.8$ & $92.5$ \\
 & Self-Consistency & $36.7$ & $28.8$ & $92.5$ \\
 & EoT (self)       & $56.7$ & $25.8$ & $96.0$ \\
\bottomrule
\end{tabular}
\end{table}

\subsection{Full critic sweep}
\label{app:sweep}

The decorrelation account predicts \emph{a priori} that the strongest, most family-decorrelated critic is best. Sweeping seven critics for a fixed Qwen3-235B reasoner (Table~\ref{tab:sweep}; reported in full without test-set selection), Claude Opus 4.8 is the best critic on \emph{every} unsaturated benchmark (GPQA and \emph{both} AIME years; on saturated MATH all critics tie within noise), and the across-year consistency is what rules out test-set fitting. Two caveats keep the story honest: critic quality is \emph{not} monotonic in raw strength (Kimi K2-Thinking and Sonnet 4.6 underperform DeepSeek V3.2 and even the same-family Qwen3-Next-80B on AIME, so a critic must actually expose \emph{this} reasoner's errors beyond merely being strong), and even the best critic only \emph{narrows} the AIME gap to debate at the CoT initializer; the composition of \S\ref{sec:results} is what closes it.

\begin{table}[ht]
\caption{Critic sweep (fixed reasoner). Opus is best on every \emph{unsaturated} benchmark (GPQA and both AIME years), consistent with the decorrelation account (on saturated MATH all critics cluster at $95.5$--$98.0$, within noise). Critic quality is not monotonic in strength (Kimi K2-Thinking, Sonnet 4.6 underperform), so the critic must genuinely expose the reasoner's errors beyond merely being strong.}
\label{tab:sweep}
\centering\small
\begin{tabular}{@{}lcccc@{}}
\toprule
\textbf{Critic (reasoner = Qwen3-235B)} & \textbf{AIME-24} & \textbf{AIME-25} & \textbf{GPQA} & \textbf{MATH} \\
\midrule
Self (Qwen3-235B)        & $56.7$ & $46.7$ & $25.8$ & $97.5$ \\
Qwen3-Next-80B (same fam.) & $63.3$ & $53.3$ & $31.8$ & $96.0$ \\
DeepSeek V3.2            & $56.7$ & $53.3$ & $33.3$ & $97.0$ \\
Kimi K2-Thinking         & $46.7$ & $36.7$ & $32.3$ & $95.5$ \\
Claude Haiku 4.5         & $50.0$ & $46.7$ & $30.3$ & $96.0$ \\
Claude Sonnet 4.6        & $56.7$ & $40.0$ & $33.3$ & $\mathbf{98.0}$ \\
\rowcolor{rowhl}
Claude Opus 4.8          & $\mathbf{73.3}$ & $\mathbf{63.3}$ & $\mathbf{37.9}$ & $96.5$ \\
\bottomrule
\end{tabular}
\end{table}

The same a-priori ordering holds when the initializer is swapped from CoT to ToT (Table~\ref{tab:sweep-tot}): Opus is again the best critic on both hard benchmarks, the same-family Qwen3-Next-80B does not beat self-critique on GPQA, and the cross-family ordering tracks decorrelation more closely than raw strength. The critic ranking is thus a property of the critic--reasoner pair, independent of the particular initializer it wraps.

\begin{table}[ht]
\caption{Critic sweep on a \emph{ToT} initializer (Qwen3-235B). The critic ranking mirrors the CoT-init sweep (Table~\ref{tab:sweep}), with Opus best on both benchmarks and the same-family critic no better than self-critique, confirming that the best critic is determined a priori by the critic--reasoner pairing, independent of the initializer.}
\label{tab:sweep-tot}
\centering\small
\begin{tabular}{@{}lcc@{}}
\toprule
\textbf{Critic (ToT init., reasoner = Qwen3-235B)} & \textbf{AIME-24} & \textbf{GPQA} \\
\midrule
Self (Qwen3-235B)          & $80.0$ & $27.8$ \\
Qwen3-Next-80B (same fam.) & $80.0$ & $26.8$ \\
DeepSeek V3.2              & $70.0$ & $28.8$ \\
Claude Sonnet 4.6          & $86.7$ & $34.3$ \\
\rowcolor{rowhl}
Claude Opus 4.8            & $\mathbf{93.3}$ & $\mathbf{39.4}$ \\
\bottomrule
\end{tabular}
\end{table}

\subsection{Inductive benchmarks: domain prompt vs.\ the verification-style critic}
\label{app:notricks}

The inductive benchmarks (MuSiQue, ARC-Challenge) are the regime where the strict attacker, designed for deductive proofs, misfires: it raises \emph{provenance} objections (``the context does not state that $X$ is $Y$'s wife'') against answers that are factually correct from the reasoner's parametric knowledge, and the reasoner complies by retracting to ``cannot be determined'', a \emph{soundness} failure (the spurious-objection rate $\epsilon$ of Appendix~\ref{app:proofs}) that breaks correct answers. This subsection isolates the cause and gives the fix used for the inductive columns of Tables~\ref{tab:bestconfig} and~\ref{tab:ds-ladder}.

\paragraph{The domain prompt is neither necessary nor sufficient.} We first confirm that the cross-model critic, and not a domain-specific prompt, is what rescues multi-hop QA, using a $2{\times}2$ ablation crossing the critic (self vs.\ Opus, the two rows of Table~\ref{tab:notricks}) with the attack prompt (the default \emph{strong} attacker vs.\ a \emph{factual} prompt that explicitly forbids objecting to retrieved facts, the two columns), on Qwen3-235B. The factual prompt partially helps the weak self-critic ($60.0{\to}65.0$, the self-critic row's \emph{strong}$\,\to\,$\emph{factual} columns) but still trails CoT ($70.7$), whereas the strong cross-model critic already reaches $72.7$ \emph{without} the factual prompt (its \emph{strong}-column entry), and adding it barely moves the number ($74.2$). The domain prompt is neither necessary nor sufficient, and the decorrelated critic alone already beats CoT.

\begin{table}[ht]
\caption{No-tricks ablation ($2{\times}2$: critic $\times$ attack prompt; Qwen3-235B, MuSiQue). The \emph{factual} column is the domain prompt that forbids objecting to retrieved facts, and the \emph{strong} column is the default attacker. The factual prompt only partially rescues the self-critic ($60.0{\to}65.0$, still $<$ CoT $70.7$), whereas the cross-model Opus critic already suffices at the strong prompt ($72.7$, no domain trick).}
\label{tab:notricks}
\centering\small
\begin{tabular}{@{}lcc@{}}
\toprule
\textbf{MuSiQue} & \textbf{strong prompt} & \textbf{factual prompt} \\
\midrule
Self-critic   & $60.0$ & $65.0$ \\
\rowcolor{rowhl}
Opus critic   & $72.7$ & $74.2$ \\
\bottomrule
\end{tabular}
\end{table}

\paragraph{The verification-style attacker fixes the soundness failure directly.} The strong cross-model critic clears CoT on Qwen ($72.7$ vs.\ $70.7$), but on DeepSeek V3.2, whose multi-hop answers lean more heavily on parametric knowledge, the same strict attacker \emph{drops below} CoT ($70.7$ vs.\ $73.0$; net $-7$ on the fixed/broke ledger), exactly the spurious-provenance failure above. Instead of patching this with a domain prompt (which only partly helps, and is a benchmark-specific trick), we address the soundness defect at its source with the \emph{verification-style} attacker (Appendix~\ref{app:prompts}, \texttt{verify} template): the critic \emph{independently re-solves} the question and objects \emph{only if} its own answer disagrees, so when reasoner and critic agree on a fact, no objection is raised and the correct answer survives. This remains adversarial (the objection is a concrete counter-answer, as opposed to a metacognitive ``is this good?'' judgment) and remains cross-model; it simply stops the critic from demanding provenance the task never required. Table~\ref{tab:verify-inductive} shows it resolves the failure on \emph{both} reasoners and \emph{both} initializers: the broke-count collapses (MuSiQue: Qwen $38{\to}1$, DeepSeek $24{\to}4$), lifting every inductive cell to match or beat the strongest baseline, with MuSiQue at $74.7$--$77.0$ (vs.\ self-consistency $77.3$, a statistical tie at the top, and above CoT/debate/ToT) and ARC-Challenge at $97.7$--$98.3$ (best or tied-best). We therefore use the verification-style attacker for the inductive columns of Tables~\ref{tab:bestconfig} and~\ref{tab:ds-ladder} (marked $^\dagger$) and the strict attacker everywhere else. The two are the same loop differing only in the attack prompt.

\begin{table}[ht]
\caption{Strict vs.\ verification-style attacker on the inductive benchmarks (Opus cross-critic). The strict attacker, tuned for deductive proofs, raises spurious provenance objections that break correct retrieved-fact answers, dropping DeepSeek \emph{below} its CoT baseline ($70.7<73.0$). The verify attacker (independently re-solve, object only on disagreement) suppresses these on both reasoners and both initializers, lifting every cell to match or beat the strongest baseline (self-consistency $77.3$ on MuSiQue, debate $98.0$ on ARC). These are the $^\dagger$ cells in Tables~\ref{tab:bestconfig} and~\ref{tab:ds-ladder}.}
\label{tab:verify-inductive}
\centering\small
\begin{tabular}{@{}llcccc@{}}
\toprule
& & \multicolumn{2}{c}{\textbf{MuSiQue}} & \multicolumn{2}{c}{\textbf{ARC-Challenge}} \\
\cmidrule(lr){3-4}\cmidrule(lr){5-6}
\textbf{Reasoner} & \textbf{EoT init.} & \textbf{strict} & \textbf{verify} & \textbf{strict} & \textbf{verify} \\
\midrule
\multirow{2}{*}{Qwen3-235B}
 & CoT & $72.7$ & $74.7$ & $96.7$ & $98.0$ \\
 & ToT & $71.3$ & $72.7$ & $95.7$ & $\mathbf{98.3}$ \\
\midrule
\multirow{2}{*}{DeepSeek V3.2}
 & CoT & $70.7$ & $76.0$ & $96.3$ & $97.7$ \\
 & ToT & $71.7$ & $77.0$ & $95.3$ & $98.0$ \\
\midrule
\multicolumn{2}{@{}l}{\emph{best baseline (either reasoner)}} & \multicolumn{2}{c}{self-cons.\ $\mathbf{77.3}$} & \multicolumn{2}{c}{debate $98.0$} \\
\bottomrule
\end{tabular}
\end{table}

\subsection{Compute accounting}
\label{app:compute}

Table~\ref{tab:compute-aime} gives the full per-method token accounting behind \S\ref{sec:results} on AIME (Qwen3-235B), including the GoT- and ToT-initialized variants. With a CoT initializer, cross-model EoT is the cheapest iterative/multi-sample method, and the cross-model critic lifts accuracy from $56.7$ to $73.3$ at \emph{lower} cost than self-play because better objections converge in fewer rounds. The GoT and ToT initializers buy higher accuracy ($90.0$ and $93.3$) at their own search cost, with the initializer alone setting the budget.

\begin{table}[ht]
\caption{Compute vs.\ accuracy on AIME-2024 (Qwen3-235B). With a CoT initializer, cross-model EoT is the cheapest iterative/multi-sample method and the cross-model critic lifts it from $56.7$ to $73.3$ at \emph{lower} cost than self-play, because better objections converge in fewer rounds. The initializer sets the cost: composed on GoT, EoT reaches $90.0$ at debate's budget, while the ToT initializer's tree search dominates ($\sim$250K tokens), the price of its peak $93.3$ (Figure~\ref{fig:pareto}).}
\label{tab:compute-aime}
\centering\small
\begin{tabular}{@{}lcc@{}}
\toprule
\textbf{Method (Qwen3-235B, AIME)} & \textbf{Tokens/problem} & \textbf{Accuracy} \\
\midrule
CoT        & $3.6$K & $33.3$ \\
Self-Consistency (16)   & $58$K  & $36.7$ \\
Best-of-$N$ (8)         & $59$K  & $33.3$ \\
Multi-round Self-Corr.  & $43$K  & $73.3$ \\
Multi-Agent Debate      & $60$K  & $83.3$ \\
EoT (CoT init., self critic)   & $49$K  & $56.7$ \\
\rowcolor{rowhl}
EoT (CoT init., Opus critic) & $\mathbf{43}$K & $73.3$ \\
\midrule
GoT                          & $41$K  & $73.3$ \\
EoT (GoT init., Opus critic) & $61$K  & $90.0$ \\
ToT                          & $250$K & $86.7$ \\
\rowcolor{rowhl}
EoT (ToT init., Opus critic) & $251$K & $\mathbf{93.3}$ \\
\bottomrule
\end{tabular}
\end{table}

\begin{figure}[ht]
\centering
\includegraphics[width=1.0\linewidth]{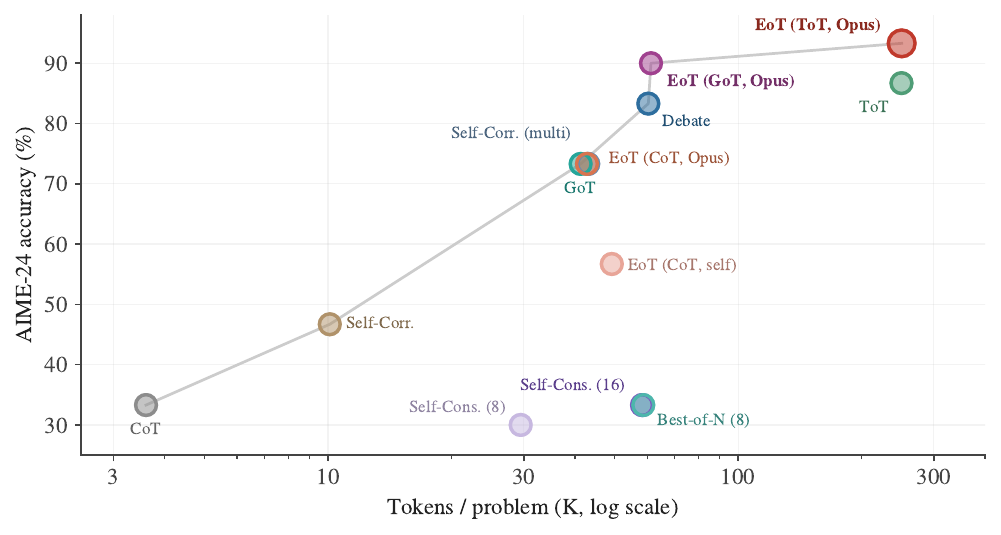}
\caption{Compute vs.\ accuracy on AIME-2024 (Qwen3-235B; log-scale token axis, grey line traces the Pareto frontier). Cross-model EoT occupies the frontier at the high-accuracy end: composed on GoT it reaches $90.0$ at debate's cost ($61$K vs.\ $60$K), the best accuracy-per-token among all methods near that budget, and on a ToT initializer it attains the highest accuracy overall ($93.3$), though the tree search makes it the most expensive ($\sim$250K tokens). With a CoT initializer, EoT ties GoT and multi-round self-correction ($73.3$ at $\sim$43K). The cheaper-than-debate regime is thus the CoT/GoT initializers, while the ToT initializer buys peak accuracy with compute.}
\label{fig:pareto}
\end{figure}

\subsection{Convergence speed by correctness}
\label{app:convergence-speed}

Section~\ref{sec:results} (Figure~\ref{fig:violin}) reports the headline separation: accuracy $93.4\%$ for round-$\leq 1$ concessions versus $51.1\%$ at the budget cap, AUC $0.78$ over all $4{,}800$ traces. Here we record the supporting detail and explain why the effect is principled. The separation is direction-consistent in every one of the five configurations (three initializers CoT/GoT/ToT, two critics self/Opus, two reasoners Qwen3-235B/DeepSeek V3.2): per-configuration correct-answer means range $1.4$--$2.8$ rounds (with $55$--$84\%$ conceding on the first attack), wrong-answer means $3.5$--$5.1$, the wrong distribution always shifted right and heavier at the cap.

Three points make this more than a curiosity. \emph{(i) It is mechanistic.} The signal falls directly out of the equilibrium framing: an answer that is already correct presents no genuine flaw, so a sound attacker concedes immediately (round~$1$), whereas a wrong answer keeps generating real objections until either it is fixed or the budget is spent, exactly the contractivity dynamics of \S\ref{sec:theory}. The right tail at the budget cap is the empirical footprint of \emph{premature convergence and oscillation} (the completeness and contractivity failures of Appendix~\ref{app:proofs}): hard wrong answers that the critic cannot conclusively break. \emph{(ii) It is EoT-native.} Fixed-budget methods (CoT, debate, self-consistency) spend the same compute on every problem by construction and therefore cannot produce such a distribution, so the signal is unavailable to them without a separate difficulty estimator. \emph{(iii) It is decorrelation-amplified.} The cross-model Opus critic sharpens the signal relative to self-play (correct-answer means drop from $2.77$ (self) to $1.39$--$1.62$ (Opus) and the first-round concede rate rises from $55\%$ to $79$--$84\%$), because a decorrelated critic both fixes more wrong answers (shifting mass out of the right tail) and stops objecting once an answer is genuinely correct (concentrating the correct mass at round~$1$). The practical consequence is an abstention rule available at inference time for free: route problems that fail to concede within $k$ rounds to a stronger model or to human review, capturing most errors at a controllable budget.

\subsection{Accuracy by iteration round}
\label{app:acck}

\begin{figure}[ht]
\centering
\includegraphics[width=0.8\linewidth]{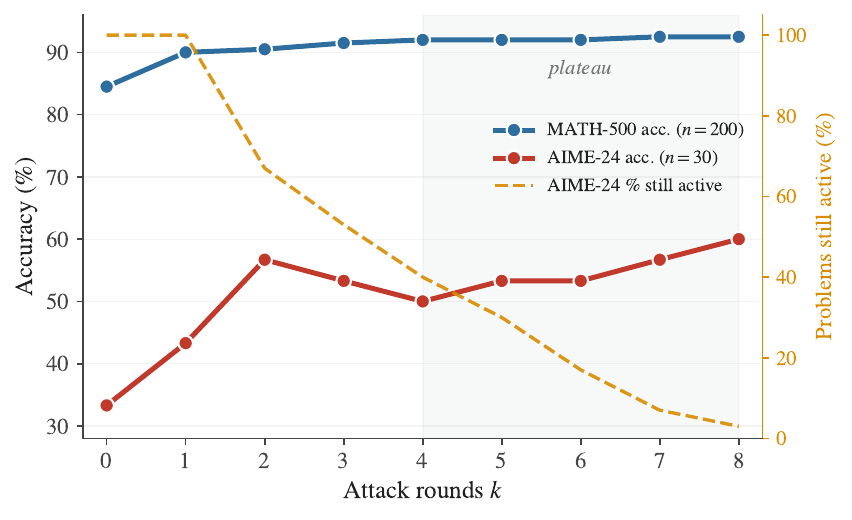}
\caption{Accuracy vs.\ attack round $k$ (Qwen3-235B, self-critique; round $0$ is the initial answer, answers frozen after convergence). Accuracy is non-decreasing in expectation, as Proposition~\ref{prop:monotonicity} predicts, and plateaus by round $4$--$5$, justifying the $K{=}7$ cap. The bulk of the gain arrives in the first two rounds. The amber dashed line (right axis) is the fraction of AIME problems still active (loop not yet terminated): it falls to $3\%$ by round $8$, so the AIME tail past round~$5$ reflects $1$--$2$ still-running problems at $n{=}30$, and all problems self-terminate by round $8$, well under the cap.}
\label{fig:acck}
\end{figure}

Tracking accuracy as a function of the attack round $k$ (Figure~\ref{fig:acck}, Qwen3-235B self-critique) confirms Proposition~\ref{prop:monotonicity}'s monotonicity prediction and locates the plateau. On MATH-500 accuracy climbs smoothly from $84.5$ (round $0$, the initial CoT answer) to $92.0$ by round $4$ and is flat thereafter, and on AIME-2024 the bulk of the gain ($33.3\to56.7$) arrives by round $2$. The plateau by round $4$--$5$ is what justifies the $K{=}7$ iteration cap used throughout: the marginal round buys essentially nothing past that point, and on a self-critic the curve plateaus \emph{below} what a cross-model critic reaches in fewer rounds (\S\ref{sec:results}).

A natural question is whether the AIME curve's apparent late wiggle ($50.0\to60.0$ over rounds $4$--$8$) signals that the loop has not converged and a larger budget would help. It does not. The loop is self-terminating instead of budget-truncated: although the iteration cap here was set to $K{=}10$, \emph{every} AIME problem halted on its own (by reaching equilibrium, by semantic convergence, or by oscillation detection) by round $8$, and none was still running at the cap. The amber curve in Figure~\ref{fig:acck} (right axis) shows the fraction of problems still active collapsing from $100\%$ to $17\%$ by round $6$ and $3\%$ by round $8$, so each accuracy datapoint past round~$5$ is moved by only one or two still-running problems (at $n{=}30$, a single problem is $3.3$ points). The tail is therefore small-sample jitter in the frozen-answer average (a problem's answer is held fixed once its loop terminates) and does not reflect genuine ongoing improvement. The two problems responsible both terminate via oscillation detection and happen to resolve correctly. The smooth MATH-500 curve ($n{=}200$) confirms this reading, since with $6.7\times$ the sample the plateau is clean. More attack rounds would change nothing, because by round $8$ there is essentially nothing left to attack.

\subsection{Critic isolation on a fixed weak reasoner}
\label{app:isolation}

\begin{figure}[ht]
\centering
\includegraphics[width=0.65\linewidth]{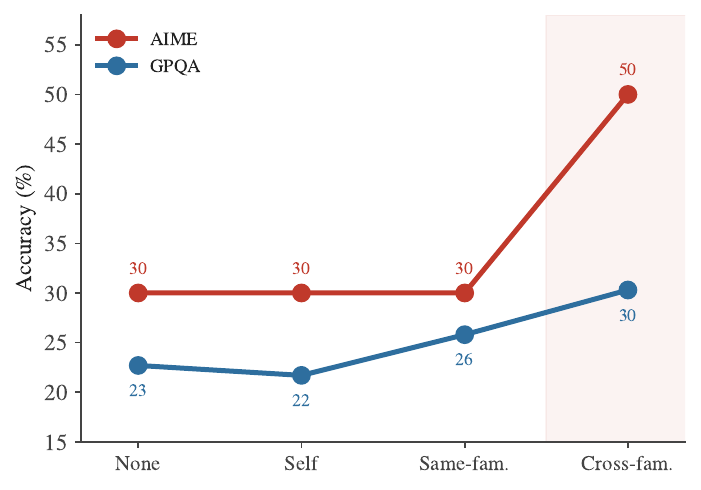}
\caption{Critic isolation (reasoner fixed at Qwen3-32B). Accuracy is flat across no-attack, self-attack, and a stronger \emph{same-family} attacker, and jumps only with a \emph{cross-family} critic: decorrelation, more than raw strength, moves the needle.}
\label{fig:slope}
\end{figure}

Holding the reasoner fixed at the weak Qwen3-32B and varying only the adversary isolates the critic as the binding constraint (Table~\ref{tab:threshold}, Figure~\ref{fig:slope}). Self-attack does nothing and a stronger \emph{same-family} attacker barely helps, while a strong \emph{cross-family} attacker rescues the same reasoner by $+20$ on AIME: consistent with decorrelation contributing beyond raw strength (a capability-matched comparison is in \S\ref{sec:expandedcap}).

\begin{table}[ht]
\caption{Holding the weak reasoner fixed and varying the critic. A strong, cross-family critic rescues a weak reasoner, whereas a same-family critic of equal-or-greater strength does not. The bottleneck lies in critique capability and \emph{decorrelation}, whereas reasoning capability is secondary.}
\label{tab:threshold}
\centering\small
\begin{tabular}{@{}lccc@{}}
\toprule
\textbf{Attacker (reasoner = Qwen3-32B)} & \textbf{AIME} & \textbf{MATH-500} & \textbf{GPQA} \\
\midrule
None (CoT)                & $30.0$ & $88.0$ & $22.7$ \\
Self (Qwen3-32B)          & $30.0$ & $86.5$ & $21.7$ \\
Qwen3-235B (same family)  & $30.0$ & $90.0$ & $25.8$ \\
Claude Sonnet 4.6 (cross-family) & $\mathbf{50.0}$ & $\mathbf{94.0}$ & $\mathbf{30.3}$ \\
\bottomrule
\end{tabular}
\end{table}

\subsection{Composition: full table and second reasoner}
\label{app:composition}

Table~\ref{tab:compose} gives the full composition comparison behind the main-results table (Table~\ref{tab:bestconfig}), including standalone ToT and the CoT-initializer EoT variant, and a second reasoner. The same recipe holds on DeepSeek V3.2 (AIME-2024 $90.0$, AIME-2025 $83.3$, GPQA $36.9$ with an Opus critic) and on a GoT initializer (Qwen3-235B: AIME-2024 $90.0$, GPQA $36.4$), confirming the effect is neither single-reasoner nor specific to one initializer.

\begin{table}[ht]
\caption{EoT composes on a stronger initializer (Qwen3-235B, all EoT variants use the same Opus cross-critic). Replacing the CoT initializer with ToT lifts EoT above Qwen-only debate on every hard benchmark, at the cost of tree search, and EoT improves on its initializer instead of competing with it (EoT with a ToT initializer $>$ ToT alone). The two EoT columns share an identical loop and critic, and only the initializer differs.}
\label{tab:compose}
\centering\small
\begin{tabular}{@{}lcccc@{}}
\toprule
\textbf{Qwen3-235B} & \textbf{Debate} & \textbf{ToT} & \textbf{EoT (CoT init.)} & \textbf{EoT (ToT init.)} \\
\midrule
AIME-2024 & $83.3$ & $86.7$ & $73.3$ & $\mathbf{93.3}$ \\
AIME-2025 & $66.7$ & $80.0$ & $63.3$ & $\mathbf{80.0}$ \\
GPQA      & $33.3$ & $35.4$ & $37.9$ & $\mathbf{39.4}$ \\
\bottomrule
\end{tabular}
\end{table}

\subsection{Statistical significance}
\label{app:significance}

Because the AIME benchmarks have only $30$ problems per year, single-year point gaps must be read with their uncertainty. We report $95\%$ bootstrap confidence intervals (CIs) on per-cell accuracy ($10$K resamples, problems sampled with replacement) and, for the headline comparisons, paired bootstrap tests that resample the per-problem win/loss \emph{difference} between two methods on the same problems, which is more powerful than comparing marginal CIs, since it controls for problem difficulty. All use the Qwen3-235B reasoner and the EoT (ToT init., Opus critic) configuration, and we report a one-sided $p$-value for the hypothesis that EoT exceeds the comparator.

\begin{table}[ht]
\caption{Bootstrap $95\%$ CIs on per-cell accuracy. On GPQA ($n{=}198$) the CIs are tight and EoT sits clearly above CoT. On AIME-24 ($n{=}30$) all CIs are wide, so single-year marginal CIs overlap and cannot by themselves separate the top methods, hence the paired tests in Table~\ref{tab:paired}.}
\label{tab:ci}
\centering\small
\begin{tabular}{@{}llcc@{}}
\toprule
\textbf{Benchmark} & \textbf{Method} & \textbf{Accuracy} & \textbf{95\% CI} \\
\midrule
\multirow{4}{*}{AIME-24 ($n{=}30$)}
 & CoT              & $33.3$ & $[16.7, 50.0]$ \\
 & Debate           & $83.3$ & $[70.0, 96.7]$ \\
 & ToT              & $86.7$ & $[73.3, 96.7]$ \\
 & \cellcolor{rowhl}EoT (ToT, Opus) & \cellcolor{rowhl}$93.3$ & \cellcolor{rowhl}$[83.3, 100]$ \\
\midrule
\multirow{4}{*}{GPQA ($n{=}198$)}
 & CoT              & $28.8$ & $[22.7, 35.4]$ \\
 & Debate           & $33.3$ & $[27.3, 39.9]$ \\
 & ToT              & $35.4$ & $[28.3, 41.9]$ \\
 & \cellcolor{rowhl}EoT (ToT, Opus) & \cellcolor{rowhl}$39.4$ & \cellcolor{rowhl}$[32.8, 46.0]$ \\
\bottomrule
\end{tabular}
\end{table}

\begin{table}[ht]
\caption{Paired bootstrap tests for the headline comparisons. EoT's advantage over multi-agent debate is significant on GPQA ($p{=}0.015$) and on the \emph{pooled} two-year AIME set ($p{=}0.007$). The single-year AIME-24 slice is directionally identical ($+10$) but underpowered at $n{=}30$ ($p{=}0.108$), which is why we report pooled AIME for the debate comparison in \S\ref{sec:results}. EoT's gain over its own ToT \emph{initializer} is positive but not significant ($p{=}0.29$): consistent with our claim that the initializer sets the ceiling and EoT refines without re-deriving, it matches or modestly improves a strong initializer without beating it outright.}
\label{tab:paired}
\centering\small
\begin{tabular}{@{}llccc@{}}
\toprule
\textbf{Comparison} & \textbf{Benchmark} & $\Delta$ & \textbf{95\% CI} & \textbf{$p$ (1-sided)} \\
\midrule
EoT (ToT, Opus) $-$ Debate & AIME-24 ($n{=}30$)      & $+10.0$ & $[-3.3, +23.3]$ & $0.108$ \\
\rowcolor{rowhl}
EoT (ToT, Opus) $-$ Debate & AIME-24+25 ($n{=}60$)   & $+11.7$ & $[+3.3, +21.7]$ & $\mathbf{0.007}$ \\
EoT (ToT, Opus) $-$ Debate & GPQA ($n{=}198$)        & $+6.1$  & $[+1.0, +11.6]$ & $\mathbf{0.015}$ \\
EoT (ToT, Opus) $-$ CoT    & GPQA ($n{=}198$)        & $+10.6$ & $[+5.1, +16.2]$ & $\mathbf{<0.001}$ \\
EoT (ToT, Opus) $-$ ToT    & AIME-24+25 ($n{=}60$)   & $+3.3$  & $[-5.0, +13.3]$ & $0.293$ \\
\bottomrule
\end{tabular}
\end{table}

\paragraph{Contamination.} A concern for any benchmark evaluation is whether gains reflect training-data exposure as opposed to reasoning. Three features of our design argue against contamination driving the EoT effect. \emph{(i) The effect is a within-reasoner delta.} Every headline number is EoT \emph{minus} a baseline on the \emph{same} reasoner and problems, so memorized problems inflate the baseline and the EoT run equally, and the \emph{gap} we report is robust to leakage. \emph{(ii) It holds on AIME-2025.} AIME-2025 was released after the training cutoff of most critics we use, yet the cross-model lift on AIME-2025 matches AIME-2024 (e.g.\ EoT (ToT, Opus) $80.0$ on both; Table~\ref{tab:bestconfig}). If memorization drove the result, the post-cutoff year should behave differently. \emph{(iii) The mechanism is benchmark-agnostic.} The decorrelation effect appears identically on GPQA and MuSiQue (whose answers are not short integers amenable to memorization) and on execution-graded HumanEval, where a memorized wrong answer simply fails the unit tests. We therefore attribute the gains to cross-model error decorrelation instead of contamination.

\subsection{Cross-critique helps an internally-deliberating reasoner}
\label{app:kimi}

The third falsifiable question of \S\ref{sec:experiments} asks whether a cross-model critic is redundant for a model that already reasons at length internally. It is not redundant: Kimi K2-Thinking, paired with an Opus cross-critic, improves from $33.3$ to $42.3$ on GPQA ($+9$) and from $85.7$ to $100$ on AIME-2025 over self-critique (this GPQA lift is the Kimi row of the cross-reasoner generalization sweep, Table~\ref{tab:crossgen}, and is previewed in \S\ref{sec:results}). (GPQA is scored on the $168/198$ problems for which Kimi emits a parseable final answer. On the hardest items it exhausts its token budget and returns empty, a capability limit of the reasoner and not of EoT.) External, decorrelated critique thus supplies error-detection that a model's own extended deliberation does not, consistent with the correlated-blind-spots account.

\subsection{Secondary ablations: granularity, attack strength, revision history}
\label{app:ablations}

These ablations support the claim of \S\ref{sec:variants} that the critic's \emph{identity} is the primary lever and the remaining design axes are secondary. All use the Qwen3-235B reasoner.

\paragraph{Attack granularity (answer-level vs.\ step-level).} Attacking the full chain at once (answer-level, our default) versus attacking individual steps before committing them (step-level) is roughly a wash, and answer-level is better on the benchmark that matters most (GPQA), so we keep the simpler answer-level loop (Table~\ref{tab:granularity}). The pattern holds under a cross-model Opus critic: step-level reaches $76.7$/$30.8$ on AIME-2024/GPQA versus answer-level's $73.3$/$37.9$, a small AIME gain bought at a clear GPQA loss.

\begin{table}[ht]
\caption{Attack granularity (Qwen3-235B, self-critique). Step-level attacking does not beat the simpler answer-level loop overall (it trades a small AIME gain for a MATH/GPQA loss), so EoT attacks the full chain by default.}
\label{tab:granularity}
\centering\small
\begin{tabular}{@{}lcccc@{}}
\toprule
\textbf{Granularity (self-critique)} & \textbf{GSM8K} & \textbf{MATH-500} & \textbf{GPQA} & \textbf{AIME-24} \\
\midrule
Answer-level (default) & $\mathbf{95.0}$ & $\mathbf{95.0}$ & $\mathbf{28.8}$ & $60.0$ \\
Step-level             & $94.0$ & $89.7$ & $24.7$ & $\mathbf{63.3}$ \\
\bottomrule
\end{tabular}
\end{table}

\paragraph{Attack strength and revision history.} \emph{Attack strength} sets how aggressively the attacker prompt searches for a flaw, across three levels: \emph{lenient} instructs the attacker to ``find any issue'' (raising an objection on the slightest doubt); \emph{strict} instructs it to ``find the most devastating objection'' (demanding the single hardest-hitting flaw); and \emph{adaptive} starts lenient and escalates to strict only on rounds where the previous objection was conceded or failed to land, spending aggression only when a light touch stalls. On the two math benchmarks with headroom (MATH-500, AIME-2024), the \emph{strict} attacker with revision history is best, decisively so on AIME ($56.7$ vs.\ $36.7$ lenient, $50.0$ adaptive, $50.0$ no-history), which is why we adopt it as the default (Table~\ref{tab:strength-history}). On GPQA the ordering \emph{inverts}: the strict setting is worst ($25.8$ vs.\ $30.8$/$31.8$), because under self-critique a more aggressive attacker manufactures more spurious objections on multiple-choice items it cannot conclusively break, the divergence failure of \S\ref{sec:theory}. This is not a contradiction but the same lesson from the other side: tuning the attacker prompt trades one benchmark against another within a narrow band, whereas swapping in a decorrelated critic lifts GPQA by $+12$ (\S\ref{sec:results}), so the critic's identity, more than the prompt knobs, is the lever. We use the strict attacker with history enabled, the best setting on the math benchmarks and the configuration all body results use.

\begin{table}[ht]
\caption{Attack strength and revision history, Qwen3-235B self-critique. The three strength levels (lenient, adaptive, strict) are defined in the text above. Each sub-block varies one axis while holding the other fixed, and the default \emph{strict attacker with revision history} (highlighted, $92.5$/$56.7$/$25.8$) anchors both. It is best on the math benchmarks (MATH-500, AIME-2024), decisively so on AIME ($56.7$ vs.\ $36.7$ lenient, $50.0$ without history), but \emph{worst} on GPQA ($25.8$), where a more aggressive self-critic raises more spurious objections on items it cannot break. Either way the spread is far smaller than swapping the critic ($+12$ to $+20$, \S\ref{sec:results}): the critic's identity, more than these knobs, is the primary lever.}
\label{tab:strength-history}
\centering\small
\begin{tabular}{@{}lccc@{}}
\toprule
\textbf{Variant (Qwen3-235B, self-critique)} & \textbf{MATH-500} & \textbf{AIME-24} & \textbf{GPQA} \\
\midrule
\multicolumn{4}{@{}l}{\emph{Attack strength} (revision history enabled)} \\
Lenient (``any issue'')        & $89.0$ & $36.7$ & $\mathbf{30.8}$ \\
Adaptive                       & $92.0$ & $50.0$ & $26.3$ \\
\rowcolor{rowhl}
Strict (default)               & $\mathbf{92.5}$ & $\mathbf{56.7}$ & $25.8$ \\
\midrule
\multicolumn{4}{@{}l}{\emph{Revision history} (strict attacker)} \\
Without prior objections       & $91.5$ & $50.0$ & $31.8$ \\
\rowcolor{rowhl}
With history (default)         & $\mathbf{92.5}$ & $\mathbf{56.7}$ & $25.8$ \\
\bottomrule
\end{tabular}
\end{table}

\subsection{Cross-model EoT generalizes across reasoners}
\label{app:fullmain}

The headline result (Table~\ref{tab:bestconfig}) fixes the reasoner at Qwen3-235B, raising the obvious question of whether the cross-model EoT win is specific to that one reasoner. Here, we demonstrate that it is not, by verifying generalization in two ways: a cross-reasoner sweep on a common benchmark (Table~\ref{tab:crossgen}), and a complete same-reasoner method ladder on a second open reasoner (Table~\ref{tab:ds-ladder}).

\paragraph{The cross-model lift is positive on every reasoner.} Table~\ref{tab:crossgen} holds the configuration fixed (CoT initializer, Opus cross-critic) and the benchmark fixed (GPQA, the one we ran cross-model on all reasoners) while varying the reasoner across a $4{\times}$ capability range and three model families (Qwen, DeepSeek, Kimi). The Opus cross-critic lifts \emph{every} reasoner over its own CoT baseline: a weak open model ($+10.6$), two open workhorses ($+9.1$, $+3.0$), and an internally-deliberating reasoner ($+9.0$). The effect is therefore a property of the cross-model critique mechanism itself, beyond the Qwen3-235B reasoner we feature in the main text.

\begin{table}[ht]
\caption{Cross-model EoT generalizes across reasoners (GPQA, CoT initializer, Opus cross-critic). The decorrelated critic lifts every reasoner over its own CoT baseline, across a $4\times$ size range and three families (Qwen, DeepSeek, Kimi), so the effect is not specific to the Qwen3-235B reasoner of Table~\ref{tab:bestconfig}. $^\dagger$Kimi scored on the $168/198$ problems it parses (\S\ref{app:kimi}).}
\label{tab:crossgen}
\centering\small
\begin{tabular}{@{}lccc@{}}
\toprule
\textbf{Reasoner (GPQA, CoT init.)} & \textbf{CoT} & \textbf{EoT (Opus critic)} & \textbf{$\Delta$} \\
\midrule
Qwen3-32B            & $22.7$ & $33.3$ & $\mathbf{+10.6}$ \\
DeepSeek V3.2        & $30.3$ & $33.3$ & $+3.0$ \\
Qwen3-235B           & $28.8$ & $37.9$ & $+9.1$ \\
Kimi K2-Thinking$^\dagger$ & $33.3$ & $42.3$ & $+9.0$ \\
\bottomrule
\end{tabular}
\end{table}

\paragraph{The full method ladder reproduces on a second reasoner.} Table~\ref{tab:ds-ladder} runs the full method suite (the same baselines as the main table plus EoT on CoT and ToT initializers, all sharing the Opus cross-critic) on DeepSeek V3.2 across all eight benchmarks. The pattern matches Qwen3-235B exactly where the thesis predicts it should: a cross-model EoT variant is the strongest method on every \emph{unsaturated} benchmark, with EoT (ToT init.) leading both AIME years and GPQA (beating debate by $+10$ on AIME-2024 and $+20$ on AIME-2025) and improving on its own ToT initializer, while EoT (CoT init.) tops execution-graded code (HumanEval $97.6$). Where the thesis predicts no separation it finds none: on saturated MATH and GSM8K every strong method clusters within $\sim$2 points (self-consistency nominally tops MATH at $96.2$), and on the inductive MuSiQue/ARC-Challenge a sampling or debate baseline edges it by $1$--$3$ points, the same no-headroom regimes where the main-table cross-model critic also only ties. We report the full grid, and the win is concentrated exactly where reasoning depth, more than retrieval or saturation, decides the answer.

\begin{table}[ht]
\caption{Full method ladder on a second reasoner (DeepSeek V3.2, per-cell accuracy, column-best in \textbf{bold}; benchmark order and baselines as in Table~\ref{tab:bestconfig}; all EoT variants share the Opus cross-critic). Mirroring the picture for Qwen3-235B, EoT (ToT init., Opus critic) leads the \emph{unsaturated deductive} benchmarks (AIME-2024 with $+10$ over debate, AIME-2025 with $+20$, and GPQA) and improves on its ToT initializer; on execution-graded code (HumanEval) the cross-model critic again tops the field ($97.6$ with the CoT initializer). On saturated MATH/GSM8K all strong methods cluster within $\sim$2 points (self-consistency nominally tops MATH). $^\dagger$On the \emph{inductive} MuSiQue/ARC-Challenge the EoT rows use the verification-style attacker (Appendix~\ref{app:notricks}): EoT tops ARC-Challenge ($98.0$, tied with debate) and reaches $77.0$ on MuSiQue, statistically tied with the best baseline (self-consistency $77.3$) and above every other.}
\label{tab:ds-ladder}
\centering\small
\setlength{\tabcolsep}{5pt}
\begin{adjustbox}{max width=\linewidth}
\begin{tabular}{@{}lcccccccc@{}}
\toprule
\textbf{DeepSeek V3.2} & \textbf{GSM8K} & \textbf{MATH} & \textbf{GPQA} & \textbf{AIME-24} & \textbf{AIME-25} & \textbf{HEval} & \textbf{MuSiQue} & \textbf{ARC-C} \\
\midrule
CoT                   & $96.0$ & $93.6$ & $30.3$ & $53.3$ & $46.7$ & $90.2$ & $73.0$ & $97.3$ \\
Self-Cons.\ (8)       & $97.0$ & $96.0$ & $26.8$ & $70.0$ & $56.7$ & $95.7$ & $\mathbf{77.3}$ & $97.0$ \\
Self-Cons.\ (16)      & $96.7$ & $\mathbf{96.2}$ & $33.3$ & $73.3$ & $56.7$ & $96.3$ & $76.0$ & $97.3$ \\
Self-Corr.\           & $95.0$ & $94.2$ & $30.8$ & $73.3$ & $63.3$ & $93.9$ & $72.3$ & $97.7$ \\
Self-Corr.\ (multi)   & $94.7$ & $95.2$ & $31.3$ & $80.0$ & $63.3$ & $90.9$ & $68.3$ & $97.7$ \\
Best-of-$N$ ($N{=}8$) & $96.3$ & $94.6$ & $30.3$ & $73.3$ & $66.7$ & $95.1$ & $72.0$ & $96.3$ \\
Debate                & $96.3$ & $95.0$ & $32.3$ & $80.0$ & $63.3$ & $64.0$ & $72.7$ & $\mathbf{98.0}$ \\
ToT                   & $96.3$ & $94.5$ & $35.9$ & $86.7$ & $66.7$ & $95.7$ & $72.3$ & $96.7$ \\
\midrule
EoT (CoT, Opus)       & $95.5$ & $95.3$ & $33.3$ & $\mathbf{90.0}$ & $73.3$ & $\mathbf{97.6}$ & $76.0^\dagger$ & $97.7^\dagger$ \\
\rowcolor{rowhl}
EoT (ToT, Opus)       & $\mathbf{97.7}$ & $95.5$ & $\mathbf{36.9}$ & $\mathbf{90.0}$ & $\mathbf{83.3}$ & $95.7$ & $77.0^\dagger$ & $\mathbf{98.0}^\dagger$ \\
\bottomrule
\end{tabular}
\end{adjustbox}
\end{table}

\subsection{EoT loop variants do not rival the critic}
\label{app:loopvariants}

We explored many refinements to the \emph{loop} itself (a revision-acceptance gate, confidence-gated oscillation handling, trajectory selection, a 3-attacker ensemble, early stopping, adaptive iteration, and regenerate-vs-revise), holding the (self) critic fixed on Qwen3-235B. None materially beats the base loop (Table~\ref{tab:loopvariants}): on AIME-24 the spread across nine variants is $46.7$--$60.0$ with base at $56.7$, and on GPQA $24.2$--$29.3$ with base at $25.8$. This is the control for our central claim: with the critic held fixed, loop engineering yields at most noise-level movement, whereas swapping in a decorrelated critic moves accuracy by $+12$ to $+20$ (\S\ref{sec:results}). The lever is the critic, and the loop is secondary.

\begin{table}[ht]
\caption{EoT loop variants, self-critique on Qwen3-235B. No refinement to the loop materially beats the base loop (the spread is within noise), confirming that the critic's identity, more than loop engineering, is the active lever.}
\label{tab:loopvariants}
\centering\small
\begin{tabular}{@{}lcccc@{}}
\toprule
\textbf{Loop variant (Qwen3-235B, self)} & \textbf{GSM8K} & \textbf{MATH-500} & \textbf{GPQA} & \textbf{AIME-24} \\
\midrule
Base EoT                 & $94.0$ & $94.7$ & $25.8$ & $56.7$ \\
Trajectory select        & $95.0$ & $95.0$ & $28.8$ & $60.0$ \\
Ensemble ($3$ attackers) & $94.0$ & $92.7$ & $28.8$ & $56.7$ \\
EoT$+$ (gate$+$osc)      & $93.5$ & $93.3$ & $29.3$ & $46.7$ \\
Revision gate            & $93.0$ & $94.0$ & $25.3$ & $46.7$ \\
Confidence-osc.\ stop    & $94.0$ & $94.3$ & $24.2$ & $56.7$ \\
Adaptive iteration       & $94.5$ & $94.3$ & $26.3$ & $50.0$ \\
Early stop               & $91.5$ & $94.0$ & $26.8$ & $56.7$ \\
Regenerate (vs.\ revise) & $94.5$ & $94.3$ & $26.8$ & $46.7$ \\
\bottomrule
\end{tabular}
\end{table}

\paragraph{Two critics do not beat one.} A natural extension is to use \emph{multiple} decorrelated critics, e.g.\ alternating two cross-family critics round-robin so each round draws a fresh perspective. We test whether this compounds the decorrelation gain by pairing the strongest critic (Opus) with a second cross-family critic (Sonnet 4.6, or DeepSeek V3.2), against the single-Opus baseline (Qwen3-235B reasoner, CoT initializer; Table~\ref{tab:multicritic}). It does not: both two-critic pools \emph{match or trail} single-Opus on every benchmark, neutral on GPQA ($37.4$ vs.\ $37.9$) and worse on AIME, where alternating in a weaker second critic spends half the rounds on lower-quality objections. One strong, decorrelated critic already captures the gain, and a second adds cost without adding accuracy. This is consistent with the central account: what matters is that \emph{some} critic decorrelated from the reasoner attacks each answer, regardless of how many do.

\begin{table}[ht]
\caption{Single vs.\ two-critic EoT (Qwen3-235B reasoner, CoT initializer; two-critic pools alternate the two critics round-robin). Adding a second decorrelated critic to the strongest one does not help: both pools match or trail single-Opus. One strong decorrelated critic suffices, and critic \emph{identity}, more than critic \emph{count}, is the lever.}
\label{tab:multicritic}
\centering\small
\begin{tabular}{@{}lccc@{}}
\toprule
\textbf{Critic pool (Qwen3-235B, CoT init.)} & \textbf{AIME-24} & \textbf{AIME-25} & \textbf{GPQA} \\
\midrule
\rowcolor{rowhl}
Opus (single)            & $\mathbf{73.3}$ & $\mathbf{63.3}$ & $\mathbf{37.9}$ \\
Opus $+$ Sonnet 4.6      & $70.0$ & $46.7$ & $37.4$ \\
Opus $+$ DeepSeek V3.2   & $53.3$ & $50.0$ & $37.4$ \\
\bottomrule
\end{tabular}
\end{table}

\subsection{Equilibrium consistency: do different initializations reach the same answer?}
\label{app:uniqueness}

The fixed-point view (\S\ref{sec:formalization}) predicts that, when the attack--revise operator contracts, iteration converges to a \emph{unique} equilibrium regardless of where it starts. We test this directly: for $100$ MATH-500 problems we run EoT (Qwen3-235B \emph{self}-critique) from five independently sampled initial answers (temperature $0.9$, distinct seeds) and ask whether the five runs reach the same final answer. We use the self-critic deliberately: it is the \emph{hardest} case for the contraction prediction, since sharing the reasoner's blind spots gives it the largest completeness defect $c$ and the contraction factor $\kappa$ closest to $1$ (Appendix~\ref{app:proofs}), so convergence here is the conservative test. It also keeps the loop single-model, isolating the initial answer as the only varied factor, and we report the Opus cross-critic for comparison below. The initializations are genuinely diverse (all $100$ problems produce five \emph{different} initial chains), so agreement at the end reflects convergence and not shared starting points.

The equilibrium is largely but not perfectly initialization-invariant: on $77\%$ of problems all five runs converge to the \emph{same} answer (normalizing by math-equivalence), and the mean modal agreement (the largest cluster of identical answers among the five) is $91.8\%$. Correctness itself is more stable still: the five runs agree on whether the problem is solved correctly $89\%$ of the time, at a pooled accuracy of $94.2\%$. The $23\%$ of problems with residual disagreement are concentrated where the theory predicts the contraction fails: hard items on which different initializations land in different basins (premature convergence at distinct wrong fixed points) or cycle (oscillation). This is the expected signature of a contraction that holds in expectation but not pointwise: consistent enough to make the equilibrium a meaningful object, with the residual variance tracing exactly the failure modes of \S\ref{sec:theory}. Repeating the experiment with the Opus cross-critic gives a similar picture at the level that matters: \emph{correctness}-agreement across the five seeds is $90.0\%$ (vs.\ $89\%$ self) at a pooled $94.4\%$ accuracy (vs.\ $94.2\%$). Answer-identity convergence is marginally looser ($67\%$ all-agree, $87.8\%$ modal, vs.\ $77\%/91.8\%$ self): the more active cross-critic raises more substantive objections, so trajectories explore more before settling, yet land on the same \emph{correctness} outcome. The decorrelated critic thus preserves equilibrium consistency where it counts (whether the problem is solved) without sharpening answer-identity agreement.

\section{\texorpdfstring{Expanded-cap experiments}{Expanded-cap experiments}}
\label{app:expandedcap}

\paragraph{Protocol.} These experiments complement the main eight-benchmark setting, whose generations were capped at $4$K output tokens per call. Every call here is capped at $30$K output tokens; this is a per-call cap, not a matched total budget, and methods are compared at their measured cost. Problems: all $30$ problems of AIME 2024, all $30$ of AIME 2025, all $30$ of HMMT February 2025, and $200$ problems from OlympiadBench (English, open-ended, competition math) drawn as a fixed random sample with seed $0$ before any method was run; the $290$ problems are distinct. No prompt was changed for these experiments. Reasoner: Qwen3-235B-A22B-Instruct-2507 (FP8), served locally with SGLang; critics and other models through hosted APIs. Grading uses \texttt{math\_verify} identically for every method, and an unparseable final answer counts as incorrect. Tokens and cost include every call (initial solution, critique, revision, feedback, debate turns, judge). Cost is estimated from measured input and output tokens at hosted-model list prices (Qwen3-235B \$$0.23$/\$$0.91$ per M input/output tokens, a representative public list price for hosted access to the same model, used as an equivalent for local serving; Opus 4.8 \$$5$/\$$25$); it is a price-equivalent estimate, not the measured cost of local inference. Mean sequential depth is the average number of model calls on the critical path, counting the initial solution and counting parallel samples or agents once (self-consistency: $1$; debate: initial answers, three rounds, and the judge, $5$). Intervals are paired percentile bootstrap $95\%$ CIs over problems ($10$K resamples). Problems that a method could not complete (context overflow) count as unsolved; this affects one AIME-2024 problem for Self-Refine. Debate uses two agents (Qwen3-235B twice, or Qwen3-235B and Opus 4.8), three rounds and a Qwen3-235B judge. On a detected cycle EoT returns the most frequent extracted answer over the trajectory (ties: the answer that appeared first), using its most recent solution text.

\begin{table}[ht]
\caption{\textbf{Expanded-cap comparison} ($30$K output-token cap per call; $n{=}290$ competition-math problems; reasoner Qwen3-235B). Tokens and cost include every call. Monetary cost is estimated from measured input and output tokens at hosted-model list prices (Qwen3-235B \$$0.23$/\$$0.91$ per M input/output tokens, a representative public list price for hosted access to the same model, used as an equivalent for our locally served model; Opus 4.8 \$$5$/\$$25$). Mean sequential depth counts model calls on the critical path (parallel samples or agents once) and is a proxy for latency dependencies, not wall-clock latency.}
\label{tab:expandedcap}
\centering\footnotesize
\setlength{\tabcolsep}{3pt}
\begin{tabular}{@{}lcccc@{}}
\toprule
\textbf{Method} & \textbf{Acc.} & \textbf{Tok.} & \textbf{\$/prob.} & \textbf{Depth} \\
\midrule
CoT & $80.3$ & $6.1$K & $0.005$ & $1$ \\
Self-consistency (8) & $82.4$ & $48.7$K & $0.043$ & $1$ \\
Self-Refine & $81.4$ & $21.9$K & $0.011$ & $2.6$ \\
Self-correction (multi) & $82.1$ & $44.9$K & $0.026$ & $8.0$ \\
Debate & $85.9$ & $62.6$K & $0.029$ & $5$ \\
\rowcolor{rowhl} EoT (self critic) & $84.8$ & $37.4$K & $0.018$ & $4.1$ \\
\midrule
Opus alone (solver) & $91.0$ & $1.8$K & $0.041$ & $1$ \\
Opus guidance, then solve & $81.0$ & $7.5$K & $0.037$ & $2$ \\
Self-Refine, Opus feedback & $91.7$ & $85.1$K & $0.196$ & $6.6$ \\
Debate, Qwen vs.\ Opus & $91.7$ & $47.5$K & $0.203$ & $5$ \\
\rowcolor{rowhl} EoT (Opus critic) & $91.4$ & $42.8$K & $0.123$ & $4.3$ \\
\bottomrule
\end{tabular}

\end{table}

\begin{table}[ht]
\caption{Expanded-cap accuracy per benchmark (reasoner Qwen3-235B unless the method names another model). With $30$ problems per benchmark, single-benchmark differences carry wide uncertainty; the pooled column is the basis for the comparisons in \S\ref{sec:expandedcap}.}
\label{tab:expandedcap-per}
\centering\footnotesize
\begin{adjustbox}{max width=\linewidth}
\begin{tabular}{@{}lccccc@{}}
\toprule
\textbf{Method} & \textbf{AIME-24} & \textbf{AIME-25} & \textbf{HMMT-25} & \textbf{Olymp.\ (200)} & \textbf{Pooled} \\
\midrule
CoT & $80.0$ & $76.7$ & $66.7$ & $83.0$ & $80.3$ \\
Self-consistency (8) & $80.0$ & $80.0$ & $63.3$ & $86.0$ & $82.4$ \\
Self-Refine & $80.0$ & $76.7$ & $73.3$ & $83.5$ & $81.4$ \\
Self-correction (multi) & $86.7$ & $76.7$ & $66.7$ & $84.5$ & $82.1$ \\
Debate & $93.3$ & $76.7$ & $70.0$ & $88.5$ & $85.9$ \\
EoT (self critic) & $96.7$ & $80.0$ & $66.7$ & $86.5$ & $84.8$ \\
\midrule
EoT (Qwen3-Next-80B critic) & $90.0$ & $76.7$ & $66.7$ & $85.0$ & $82.8$ \\
EoT (DeepSeek-V3.2 critic) & $86.7$ & $76.7$ & $70.0$ & $87.0$ & $84.1$ \\
EoT (Sonnet 4.6 critic) & $93.3$ & $83.3$ & $76.7$ & $87.0$ & $86.2$ \\
\midrule
Opus guidance, then solve & $83.3$ & $70.0$ & $66.7$ & $84.5$ & $81.0$ \\
Self-Refine, Opus feedback & $93.3$ & $93.3$ & $93.3$ & $91.0$ & $91.7$ \\
Debate, Qwen vs.\ Opus & $96.7$ & $93.3$ & $96.7$ & $90.0$ & $91.7$ \\
EoT (Opus critic, error-focused prompt) & $83.3$ & $70.0$ & $70.0$ & $84.5$ & $81.4$ \\
EoT (Opus critic) & $100.0$ & $90.0$ & $86.7$ & $91.0$ & $91.4$ \\
\midrule
Opus 4.8 CoT (solver) & $96.7$ & $100.0$ & $93.3$ & $88.5$ & $91.0$ \\
EoT (Opus reasoner, Qwen3-235B critic) & $96.7$ & $96.7$ & $83.3$ & $86.5$ & $88.3$ \\
\bottomrule
\end{tabular}
\end{adjustbox}
\end{table}

\paragraph{Paired differences (pooled, $n{=}290$).} EoT (self) minus: CoT $+4.5$ [$+1.4$, $+7.6$]; Self-Refine $+3.4$ [$+0.7$, $+6.6$]; self-correction $+2.8$ [$+0.3$, $+5.5$]; self-consistency (8) $+2.4$ [$-0.7$, $+5.5$]; debate $-1.0$ [$-3.8$, $+1.4$]. EoT (Opus) minus: Self-Refine with Opus feedback $-0.3$ [$-3.1$, $+2.4$]; Qwen--Opus debate $-0.3$ [$-3.1$, $+2.8$]; Opus guidance $+10.3$ [$+6.6$, $+14.5$]; error-focused EoT $+10.0$ [$+6.2$, $+13.8$]; Opus alone $+0.3$ [$-3.1$, $+3.8$]. Error-focused EoT minus CoT: $+1.0$ [$-2.4$, $+4.5$]. Sonnet-critic minus Qwen3-Next-80B-critic EoT: $+3.4$ [$+1.0$, $+6.2$].

\paragraph{Token breakdown for the Opus methods} (mean per problem, Qwen input / output; Opus input / output). Opus alone: -- ; $0.3$K / $1.6$K. Opus guidance: $1.1$K / $4.9$K; $0.2$K / $1.3$K. Self-Refine with Opus feedback: $51.6$K / $13.0$K; $17.0$K / $3.5$K. Qwen--Opus debate: $15.0$K / $12.0$K; $16.2$K / $4.3$K. EoT with Opus critic: $11.1$K / $13.7$K; $17.2$K / $0.9$K.

\paragraph{Baselines.} \emph{Self-Refine}~\citep{madaan2023selfrefine} uses the same initial answer as EoT and at most $7$ feedback rounds; in the self-critic condition the reasoner gives its own feedback, and in the Opus condition Opus gives feedback and the same Qwen3-235B reasoner revises. The feedback prompt asks the critic to ``point out what is wrong or could be improved, and how to improve it'' or reply ``NO FURTHER IMPROVEMENT NEEDED'', and the refine prompt receives the full history of attempts and feedback. \emph{Guidance before solving} asks Opus for ``the right approach, the key steps, and common pitfalls'' without the final answer, after which Qwen3-235B solves with the guidance. The \emph{error-focused} critic uses the strict attack prompt with the added instruction to ``only say WHERE the error is and WHAT KIND of error it is. Do NOT give the correct value, the correct final answer, a corrected formula, or any hint about how to fix it.''

\paragraph{What objections contain.} We classified every objection that led to a revision (Opus: $367$ objections on $94$ problems; self critic: $318$ on $94$) with an LLM judge (Qwen3-235B), which saw the problem and the objection but not which model wrote it, into \emph{states the answer}, \emph{gives repair} (corrected values or steps, no final answer), or \emph{identifies the error only}, plus an exact string check for AIME integers. Opus: $26\%$ / $21\%$ / $54\%$; self critic: $3\%$ / $14\%$ / $84\%$; error-focused Opus: $0\%$ / $8\%$ / $91\%$ (rows may not sum to $100\%$ because of rounding). In a small manual spot-check of $12$ random Opus objections the judge missed two answer-stating objections, so the answer-stating share may be an underestimate. $28$ of the $34$ problems that the Opus critic fixed received at least one answer-stating objection, versus $2$ of $17$ for the self critic.

\paragraph{Accuracy by round} ($n{=}290$; answers frozen once the loop stops). Opus critic: $80.3$ (round $0$), $89.3$, $89.7$, $91.0$ (round $3$), $91.4$ (final); mean $1.26$ revisions per problem. Self critic: $80.3$, $81.0$, $83.8$, $84.1$, $84.8$.

\paragraph{Error overlap.} For each critic we run it alone (CoT) on the same problems and report its accuracy, the $\phi$ correlation between its error indicator and the reasoner's, and $P(\text{critic wrong}\mid\text{reasoner wrong})$: Qwen3-Next-80B $76.6$ / $0.63$ / $0.77$; DeepSeek-V3.2 $73.8$ / $0.57$ / $0.77$; Sonnet 4.6 $76.6$ / $0.42$ / $0.60$; Opus 4.8 $91.0$ / $0.27$ / $0.25$. This standalone solver-error overlap is a proxy for complementarity; it does not measure whether the critic detects the errors in the reasoner's actual solution.

\paragraph{Round-one transition statistics and acceptance.} We report the initial accuracy $p_0$, the probability $c$ that the critic raises no objection to a wrong answer, the probability $\epsilon$ that it objects to a correct answer, and the probability $\rho$ that such an objection corrupts the answer, together with the observed round-one repairs and corruptions (percentage points): Qwen + Opus $p_0{=}0.80$, $c{=}0.18$, $\epsilon{=}0.20$, $\rho{=}0.04$ ($+9.7$, $-0.7$); Qwen + self $p_0{=}0.80$, $c{=}0.23$, $\epsilon{=}0.21$, $\rho{=}0.06$ ($+1.7$, $-1.0$); Opus + Qwen critic $p_0{=}0.91$, $c{=}0.65$, $\epsilon{=}0.34$, $\rho{=}0.15$ ($+1.0$, $-4.5$). These are selected statistics, not a full estimate of the parameters of Appendix~\ref{app:proofs} ($s$ and $r$ are not separately identified from final answers). The round-one net changes ($+9.0$, $+0.7$, $-3.5$) have the same sign as the final changes ($+11.0$, $+4.5$, $-2.8$), which also reflect later rounds. Termination types (self critic / Opus critic, share of the $290$ problems): critic concession $87.2\%$ / $80.7\%$, unchanged revision $5.9\%$ / $8.6\%$, round cap $4.5\%$ / $6.2\%$, cycle resolution $2.4\%$ / $4.5\%$. Among critic-accepted answers, $91\%$ (self critic) and $95\%$ (Opus) are correct, versus $46\%$ and $77\%$ for answers returned by cycle resolution, an unchanged revision, or the round cap.

\section{Convergence Proofs}
\label{app:proofs}

This appendix makes Propositions~\ref{prop:monotonicity}--\ref{prop:convergence} precise and proves them. Section~\ref{sec:theory} states them informally. The precise versions are \emph{conditional}, and stating those conditions exactly is what gives the theory its predictive content (each violated condition corresponds to a named, observed failure mode). We first fix a probabilistic model of the loop, then prove a one-step accuracy bound (Proposition~\ref{prop:monotonicity}) and an almost-sure convergence-rate result (Proposition~\ref{prop:convergence}), and finally relate the constants to the decorrelation thesis.

\subsection*{D.1\quad Probabilistic model of the attack--revise loop}

Fix a problem $P$ with gold answer $y^*$. Let $\textsc{ans}:\mathcal{A}\to\mathcal{Y}$ extract the final answer from a reasoning state, and call a state \emph{correct} if $\textsc{ans}(a)=y^*$ and \emph{wrong} otherwise. The loop produces a stochastic sequence $a_0,a_1,\dots$ with $a_{i+1}=T(a_i)$, where the randomness is over the attacker's and reviser's sampled outputs. Write $\mathcal{F}_i=\sigma(a_0,\dots,a_i)$ for the natural filtration and let
\[
X_i := \mathbf{1}[\textsc{ans}(a_i)=y^*]\in\{0,1\}, \qquad \text{so } \text{Acc}(a_i)=\mathbb{E}[X_i].
\]
The transition $a_i\mapsto a_{i+1}$ is governed by four conditional probabilities, which we take as the primitive parameters of the critic--reasoner pair (assumed time-homogeneous and, for the one-step result, dependent on $a_i$ only through its correctness, a first-order Markov approximation we state explicitly as it is the one substantive idealization):

\begin{assumption}[Loop parameters]
\label{ass:params}
There exist constants $s,c,\epsilon,r,\rho\in[0,1]$ such that, conditional on $\mathcal{F}_i$,
\begin{enumerate}
\itemsep0.1em
\item \emph{(Soundness on wrong states)} given that an objection is raised against a \emph{wrong} state, it identifies a genuine error with probability $s:=P(\text{flaw real}\mid o\neq\bot,\ X_i=0)$;
\item \emph{(Completeness defect)} a wrong state draws \emph{no} objection with probability $c:=P(o=\bot\mid X_i=0)<1$;
\item \emph{(Soundness defect / false-objection rate)} a correct state draws a (spurious) objection with probability $\epsilon:=P(o\neq\bot\mid X_i=1)$;
\item \emph{(Repair rate)} a revision prompted by a \emph{genuine} flaw on a wrong state reaches a correct answer with probability $r:=P(X_{i+1}=1\mid X_i=0,\ o\neq\bot,\ \text{flaw real})$;
\item \emph{(Corruption rate)} a revision prompted by a \emph{spurious} objection on a correct state lands on a wrong answer with probability $\rho:=P(X_{i+1}=0\mid X_i=1,\ o\neq\bot)$.
\end{enumerate}
\end{assumption}

Two remarks. First, soundness ($s$) and the soundness defect ($\epsilon$) are \emph{distinct} parameters (one conditions on an objection being raised, the other on the underlying answer being correct), so soundness alone does \emph{not} bound $\epsilon$, and the informal ``sound $\Rightarrow$ monotone'' of \S\ref{sec:theory} is true only once $\epsilon$ is separately controlled, which we make explicit below. Second, a revision prompted by a real flaw on a wrong answer cannot make a correct answer wrong (there is no correct answer to lose), so the only downward transition is the $\epsilon\rho$ channel out of the correct state. Third, the parameters do not fully specify the wrong-state dynamics (a wrong answer may receive a genuine objection with probability $(1-c)s$, a spurious one with probability $(1-c)(1-s)$, or none with probability $c$), but the one-step accuracy result needs only the \emph{upward} current, and every non-genuine branch from a wrong state keeps $X_{i+1}=0$ (a wrong-to-wrong swap or a no-op), so it contributes zero to the accuracy drift regardless of its internal split. This is why Lemma~\ref{lem:drift} depends on the wrong-state parameters only through the product $(1-c)sr$, and we do not need to pin down the wrong-to-wrong transition law.

\subsection*{D.2\quad One-step accuracy change (Proposition~\ref{prop:monotonicity})}

\begin{lemma}[One-step accuracy drift]
\label{lem:drift}
Under Assumption~\ref{ass:params},
\[
\text{Acc}(a_{i+1})-\text{Acc}(a_i) \;=\; \underbrace{(1-X\text{-mass})\,(1-c)\,s\,r}_{\text{repairs from wrong}} \;-\; \underbrace{(X\text{-mass})\,\epsilon\,\rho}_{\text{corruptions from correct}},
\]
where $X\text{-mass}:=\text{Acc}(a_i)=P(X_i=1)$. Concretely, writing $p:=P(X_i=1)$,
\[
\Delta_i \;:=\; \text{Acc}(a_{i+1})-\text{Acc}(a_i) \;=\; (1-p)\,(1-c)\,s\,r \;-\; p\,\epsilon\,\rho.
\]
\end{lemma}

\begin{proof}
Condition on $X_i$ and apply the law of total expectation to $X_{i+1}-X_i$. \emph{Wrong state ($X_i=0$, probability $1-p$).} The state can only move up. An upward move requires (a) an objection, raised with probability $1-c$; (b) the objection being genuine, probability $s$; and (c) a successful repair, probability $r$. A spurious objection ($1-s$) on a wrong state either leaves it wrong or swaps one wrong answer for another, contributing $0$ to $\mathbb{E}[X_{i+1}-X_i\mid X_i=0]$ in either case (the indicator stays $0$). Hence $\mathbb{E}[X_{i+1}-X_i\mid X_i=0]=(1-c)\,s\,r\ge 0$. \emph{Correct state ($X_i=1$, probability $p$).} The state can only move down, which requires a (necessarily spurious) objection, probability $\epsilon$, followed by a corrupting revision, probability $\rho$; thus $\mathbb{E}[X_{i+1}-X_i\mid X_i=1]=-\epsilon\rho\le 0$. Taking the outer expectation, $\Delta_i=\mathbb{E}[X_{i+1}-X_i]=(1-p)(1-c)sr-p\,\epsilon\rho$.
\end{proof}

\begin{proposition}[Monotonicity under a competent, calibrated critic]
\label{prop:monotonicity-formal}
Under Assumption~\ref{ass:params} with $s>0$, $c<1$, and $r>0$, expected accuracy is non-decreasing at step $i$, i.e.\ $\Delta_i\ge 0$, if and only if the false-objection rate satisfies
\[
\epsilon \;\le\; \frac{1-p}{p}\cdot\frac{(1-c)\,s\,r}{\rho} \qquad (\text{vacuous when }\rho=0).
\]
In particular, if the critic never corrupts a correct answer ($\rho=0$, or $\epsilon=0$) then $\Delta_i\ge0$ unconditionally, and $\Delta_i>0$ whenever wrong-answer mass remains ($p<1$); and the iteration is monotone at \emph{every} step (hence $\text{Acc}(a_{i+1})\ge\text{Acc}(a_i)$ for all $i$) provided the bound holds at the running accuracy $p=\text{Acc}(a_i)$, which is easiest to satisfy early (small $p$) and tightens as accuracy rises.
\end{proposition}

\begin{proof}
Immediate from Lemma~\ref{lem:drift}: $\Delta_i\ge0 \iff (1-p)(1-c)sr\ge p\,\epsilon\rho$, which rearranges to the displayed bound when $\rho>0$; when $\rho=0$ the negative term vanishes and $\Delta_i=(1-p)(1-c)sr\ge0$, strictly positive iff $p<1$ (using $c<1,s>0,r>0$). The monotonicity-at-every-step claim is the per-step inequality applied along the trajectory.
\end{proof}

This is the precise form of Proposition~\ref{prop:monotonicity}: soundness on wrong states ($s>0$) and completeness ($c<1$) guarantee a \emph{positive} repair current out of the wrong state, but global monotonicity additionally requires the false-objection rate $\epsilon$ to sit below the threshold above; otherwise the $\epsilon\rho$ corruption current dominates once accuracy $p$ is high. The failure of this inequality (large $\epsilon$) is exactly \emph{divergence} / ``overthinking'' (\S\ref{sec:results}): a critic that manufactures objections to correct answers. Because the threshold scales as $(1-p)/p$, divergence appears first on saturated benchmarks (high $p$, little wrong-answer mass to offset corruption), precisely the regime where Appendix~\ref{app:headroom} reports a mild overthinking penalty under self-play.

\subsection*{D.3\quad Convergence and rate (Proposition~\ref{prop:convergence})}

For convergence we measure progress by a potential $V(a):=d(\textsc{ans}(a),y^*)\ge0$, where $d$ is any metric on the (finite, per-problem) answer set $\mathcal{Y}$ with $V(a)=0\iff\textsc{ans}(a)=y^*$; the binary choice $V=1-X$ is admissible and recovers the accuracy reading.

A clarification on what the next result does and does not establish. We do \emph{not} prove that EoT's operator $T$ is contractive from the primitive critic parameters of D.1; contraction is an \emph{identified} condition (the precise hypothesis $(\star)$ under which the loop provably converges) and is not asserted for every critic. The content of Proposition~\ref{prop:convergence-formal} is therefore conditional (``\emph{if} $(\star)$, \emph{then} geometric convergence''), and its value is that it pins convergence to a single measurable critic property and lets us read off the rate. Whether $(\star)$ \emph{holds} is exactly what \S\ref{sec:results} probes empirically: the round-distribution evidence (Appendix~\ref{app:convergence-speed}) is a direct estimate of the contraction factor, and the failure of $(\star)$ is what produces the pathologies below. The link to D.1 is one-directional but informative: the binary potential $V=1-X$ has $\mathbb{E}[V(a_{i+1})\mid\mathcal F_i]=(1-X_i)(1-(1-c)sr)+X_i\,\epsilon\rho$, so on the wrong state $(\star)$ reduces to the repair current $(1-c)sr>0$ (completeness and soundness), while a non-zero corruption current $\epsilon\rho$ on the correct state is what can push the conditional ratio above $\kappa\ge1$; i.e.\ $(\star)$ is the same balance of repair-over-corruption that Lemma~\ref{lem:drift} already exhibited, now required to hold \emph{contractively} instead of merely in net.

\begin{proposition}[Geometric convergence in expectation and almost surely]
\label{prop:convergence-formal}
Suppose the attack--revise operator is \emph{contractive in expectation}: there is $\kappa\in[0,1)$ with
\begin{equation}
\mathbb{E}\!\left[V(a_{i+1})\mid \mathcal{F}_i\right] \;\le\; \kappa\,V(a_i)\qquad\text{for all }i.
\tag{$\star$}
\end{equation}
Then: \emph{(a)} $\mathbb{E}[V(a_i)]\le\kappa^{\,i}\,\mathbb{E}[V(a_0)]$, so $\mathbb{E}[V(a_i)]<\delta$ after $i\ge \log(\mathbb{E}[V(a_0)]/\delta)/\log(1/\kappa)=O(\log(1/\delta))$ steps; \emph{(b)} if moreover $V$ takes finitely many values (as when the answer space $\mathcal{Y}$ is finite), $V(a_i)\to0$ almost surely, i.e.\ in the idealized iteration without a round cap the iterates reach and remain at a correct answer with probability one (a correct answer need not be critic-accepted); and \emph{(c)} if in addition $V$ is integer-valued with $V\ge1$ off the target (e.g.\ $V=1-X$, or any integer answer-distance), the expected hitting time $\tau:=\inf\{i:V(a_i)=0\}$ satisfies $\mathbb{E}[\tau]\le \mathbb{E}[V(a_0)]/(1-\kappa)$.
\end{proposition}

\begin{proof}
\emph{(a)} Taking expectations in $(\star)$ and using the tower property, $\mathbb{E}[V(a_{i+1})]\le\kappa\,\mathbb{E}[V(a_i)]$; iterating gives $\mathbb{E}[V(a_i)]\le\kappa^i\mathbb{E}[V(a_0)]$. Setting the right side $<\delta$ and solving for $i$ yields the stated step count.

\emph{(b)} The process $V(a_i)\ge0$ together with $(\star)$ makes $V(a_i)$ a non-negative supermartingale: $\mathbb{E}[V(a_{i+1})\mid\mathcal F_i]\le\kappa V(a_i)\le V(a_i)$. By the supermartingale convergence theorem it converges almost surely to an integrable limit $V_\infty\ge0$. To identify $V_\infty=0$: from (a), $\mathbb{E}[V(a_i)]\to0$, and since $V(a_i)\to V_\infty$ a.s.\ with $V\ge0$, Fatou's lemma gives $\mathbb{E}[V_\infty]\le\liminf_i\mathbb{E}[V(a_i)]=0$, so $V_\infty=0$ a.s. Because $\mathcal{Y}$ is finite, $V$ takes values in a finite set bounded below by a gap $v_{\min}>0$ off the target; $V_\infty=0$ then forces $V(a_i)=0$ for all large $i$ almost surely, i.e.\ absorption at a correct answer.

\emph{(c)} Assume $V$ is integer-valued with $V(a)\ge1$ whenever $\textsc{ans}(a)\ne y^*$, so that $V(a_i)\ge\mathbf 1[V(a_i)\ge1]$ pointwise. Condition $(\star)$ then gives the drift
\[
\mathbb{E}[V(a_{i+1})-V(a_i)\mid\mathcal F_i]\le-(1-\kappa)V(a_i)\le-(1-\kappa)\,\mathbf 1[V(a_i)\ge1],
\]
so $M_i:=V(a_i)+(1-\kappa)\sum_{j<i}\mathbf 1[V(a_j)\ge1]$ is a non-negative supermartingale. We first bound $\mathbb{E}[\tau]$, then apply optional stopping (it does not apply to $\tau$ directly without an integrability check). For the bounded stopping time $\tau\wedge n$, optional stopping for the bounded case gives $\mathbb{E}[M_{\tau\wedge n}]\le \mathbb{E}[M_0]=\mathbb{E}[V(a_0)]$. Since $M_{\tau\wedge n}\ge (1-\kappa)\sum_{j<\tau\wedge n}\mathbf 1[V(a_j)\ge1]=(1-\kappa)\,(\tau\wedge n)$ (every step before absorption has $V\ge1$), we get $(1-\kappa)\,\mathbb{E}[\tau\wedge n]\le\mathbb{E}[V(a_0)]$ for all $n$. Letting $n\to\infty$, monotone convergence yields $(1-\kappa)\,\mathbb{E}[\tau]\le\mathbb{E}[V(a_0)]$, i.e.\ $\mathbb{E}[\tau]\le\mathbb{E}[V(a_0)]/(1-\kappa)$; in particular $\tau<\infty$ a.s., which is the integrability fact that retroactively licenses the limit. This also sharpens the step count of part~(a) from an $\epsilon$-accuracy horizon to a finite expected hitting time.
\end{proof}

\paragraph{Why the two failure modes are exactly the two ways $(\star)$ fails.} Condition $(\star)$ bundles the requirements on the critic, and each can break in one way, matching the empirics of \S\ref{sec:results}. \emph{Premature convergence} is the case where the loop halts at a \emph{wrong} fixed point $\hat a$: $\textsc{ans}(\hat a)\ne y^*$ yet $\text{Atk}(P,\hat a)=\bot$, so the operator stops with $V(\hat a)>0$. This is a \emph{completeness} failure ($c$ is effectively $1$ at $\hat a$), and $(\star)$ fails because no contraction acts: the chain is absorbed above the target. \emph{Oscillation} is the case where $V$ fails to contract on a recurrent set ($\kappa\ge1$ along a cycle $\textsc{ans}(a_i)=\textsc{ans}(a_j)$, $j<i-1$): a revision trades one flaw for another of equal potential. EoT's countermeasures attack exactly these: passing the objection history $H$ to the reviser forbids re-introducing a fixed flaw (raising $r$ and lowering the chance of a non-contractive swap), and explicit cycle detection (\S\ref{sec:method}) truncates any residual oscillation and returns the trajectory majority, restoring termination when $(\star)$ would not hold globally.

\subsection*{D.4\quad Interpretation: reading the constants through the decorrelation lens}

The two results are conditional by design, and the conditions are critic properties: monotonicity (Prop.~\ref{prop:monotonicity-formal}) needs a small false-objection rate $\epsilon$, and convergence (Prop.~\ref{prop:convergence-formal}) needs a contraction factor $\kappa<1$. This subsection is \emph{interpretive} and proves nothing new: D.1--D.3 contain no decorrelation parameter, so the claims below are a reading of how the constants \emph{should} move with critic--reasoner correlation, motivating the empirics of \S\ref{sec:results} without following from the proofs. With that caveat, the heuristic is the following. A \emph{self}-critic is plausibly doubly disadvantaged. Sharing the reasoner's blind spots should inflate the completeness defect $c$ on exactly the problems the reasoner gets wrong (the flaw the model made is the flaw it cannot see), pushing $\kappa$ toward $1$ and producing the premature-convergence tail, and on correct answers a self-critic's calibration errors should raise $\epsilon$, eroding the monotonicity margin. A \emph{decorrelated cross-model critic} should improve both constants: with errors closer to independent of the reasoner's, it both finds residual flaws the reasoner missed (smaller $c$, hence $\kappa<1$ and faster geometric decay) and is less prone to inventing objections to answers the reasoner got right (smaller $\epsilon$, hence a wider monotonicity threshold). We do not derive these dependencies from a model of correlation here (doing so would require formalizing the joint law of reasoner and critic errors, which we leave to future work), but they are exactly the qualitative predictions our experiments test: the round-distribution evidence of Appendix~\ref{app:convergence-speed} (correct answers conceding at round~$1$, the cross-model critic shrinking the budget-cap tail) is the empirical signature we would expect of a smaller $\kappa$ and $\epsilon$, and it is what we observe.

\section{Broader Impact: EoT as Training-Free Red-Teaming}
\label{app:safety}

EoT's adversarial probing is structurally red-teaming, and the decorrelation finding has a safety reading: a model is a poor auditor of its own outputs precisely because it shares its own blind spots, so robust verification should come from a decorrelated external critic. Outputting only answers that survive cross-model attack is a lightweight, training-free check that needs no separately trained reward model or verifier.

\end{document}